\documentclass[journal]{IEEEtran}
\usepackage{amsmath,amsfonts}
\usepackage{algorithmic}
\usepackage{algorithm}
\usepackage{array}
\usepackage{textcomp}
\usepackage{svg}
\usepackage[utf8]{inputenc}   
\usepackage[T1]{fontenc}      
\usepackage{siunitx}
\usepackage{amssymb}
\usepackage{multirow}  
\immediate\write18{mkdir -p images/Gazebo/CLIK/}
\usepackage{amsthm}
\usepackage{booktabs}  

\usepackage[table]{xcolor}
\definecolor{bsident}{HTML}{0A6ED1}
\definecolor{bsdatasheet}{HTML}{D62B4B}
\definecolor{compositeabs}{HTML}{0B6E2E}
\definecolor{tabband}{HTML}{ECEFF2}
\definecolor{tabgrid}{HTML}{A0A7B0}
\usepackage{booktabs}
\usepackage{multirow,hhline,tabularx}

\definecolor{seaHead}{HTML}{C9DAEE}
\definecolor{seaLight}{HTML}{EEF3FA}
\definecolor{compHead}{HTML}{C4E3DC}
\definecolor{compLight}{HTML}{EDF7F4}
\definecolor{vsaHead}{HTML}{F2DDB8}
\definecolor{vsaLight}{HTML}{FBF4E8}

\definecolor{compositeabs}{HTML}{1E9E45} 
\definecolor{compositeabs}{HTML}{0B6E2E}

\usepackage[nolist,nohyperlinks]{acronym}
\usepackage{stfloats}
\usepackage[font=small]{subcaption}
\usepackage[font=small]{caption}
\usepackage{url}
\usepackage[normalem]{ulem}
\usepackage{xcolor}
\usepackage{verbatim}
\usepackage{graphicx}
\usepackage{subcaption}
\usepackage{cite}
\usepackage[colorlinks=true, linkcolor=blue, citecolor=blue]{hyperref}
\usepackage{orcidlink}
\usepackage{censor}

\newtheorem{theorem}{Theorem}
\newtheorem{lemma}{Lemma}

\usepackage{enumitem}
\usepackage{ulem}

\newcommand\db[1]{{{#1}}}

\usepackage[capitalise]{cleveref}

\crefname{equation}{}{}
\Crefname{equation}{}{}
\crefname{table}{Tab.}{Tab.}
\Crefname{table}{Tab.}{Tab.}
\crefname{section}{Sec.}{Sec.}
\Crefname{section}{Sec.}{Sec.}

\acrodef{VSAs}[VSAs]{Variable Stiffness Actuators}
\acrodef{SEAs}[SEAs]{Series Elastic Actuators}
\acrodef{ASRs}[ASRs]{Articulated Soft Robots} 
\acrodef{A-A VSAs}[A-A VSAs]{Agonistic-Antagonistic Variable Stiffness Actuators}
\acrodef{DoFs}[DoFs]{Degrees of Freedom}
\acrodef{CSRs}[CSRs]{Continuum Soft Robots}
\acrodef{ASRs}[ASRs]{Articulated Soft Robots}
\acrodef{pHRI}[pHRI]{physical Human-Robot Interaction}
\acrodef{NSD}[NSD]{Negative Semi-Definite}
\acrodef{ESP}[ESP]{Elastic Structure Preserving}
\acrodef{ILC}[ILC]{Iterative Learning Control}
\acrodef{DDP}[DDP]{Differential Dynamic Programming}
\acrodef{PE}[PE]{Persistent Excitation}
\acrodef{SE}[SE]{Sufficient Excitation}
\acrodef{SEA}[SEA]{Series Elastic Actuator}
\acrodef{A VSA}[A VSA]{Adjuster Variable Stiffness Actuator}
\acrodef{AA VSA}[A-A VSA]{Agonistic-Antagonistic Variable Stiffness Actuator}
\acrodef{RMSE}[RMSE]{Root Mean Square Error}

\definecolor{softred}{rgb}{1,0.5,0.5}   
\definecolor{softgreen}{rgb}{0.5,1,0.5} 
\definecolor{pastelRed}{rgb}{0.796, 0.196, 0.204}
\definecolor{pastelGreen}{rgb}{0.133, 0.545, 0.133}

\title{Residual-based Composite Adaptive Backstepping Control for Articulated Soft Robots with Uncertain Elastic Model}

\author{\db{Samuele~Bordini$^{*}$\,\orcidlink{https://orcid.org/0009-0003-5581-6672}}\db{,~\IEEEmembership{Member,~IEEE,}}
\db{Riccardo~Kristen~Simi$^{*}$\,\orcidlink{https://orcid.org/0009-0005-4156-6603}}\db{,~\IEEEmembership{Member,~IEEE,}}
\db{Manuel~Giuseppe~Catalano\,\orcidlink{https://orcid.org/0000-0003-1950-6186}}\db{,~\IEEEmembership{Member,~IEEE,}}
\db{Alessandro~De~Luca\,\orcidlink{https://orcid.org/0000-0003-0897-3547}}\db{,~\IEEEmembership{Life~Fellow,~IEEE,}}
\db{Antonio~Bicchi\,\orcidlink{https://orcid.org/0000-0001-8635-5571}}\db{, ~\IEEEmembership{Life~Fellow,~IEEE,}}
\db{and}~\db{Giorgio~Grioli\,\orcidlink{https://orcid.org/0000-0002-5310-2997}}\db{, ~\IEEEmembership{Senior~Member,~IEEE}} 

\thanks{\db{$^{*}$Samuele Bordini and Riccardo Kristen Simi contributed equally to this work.}}%
\thanks{\db{Samuele Bordini and Riccardo Kristen Simi are with the Research Center ``Enrico Piaggio'' and the Department of Information Engineering, University of Pisa, 56126 Pisa, Italy (e-mail: samuele.bordini@phd.unipi.it; riccardo.simi@phd.unipi.it).}}%
\thanks{\db{Manuel Giuseppe Catalano is with the Physical AI Technologies for HumanRobot CoEvolution Research Line, Istituto Italiano di Tecnologia, 16163 Genova, Italy.}}%
\thanks{\db{Alessandro De Luca is with the Department of Computer, Control and Management Engineering, Sapienza University of Rome, 00185 Rome, Italy.}}%
\thanks{\db{Antonio Bicchi and Giorgio Grioli are with the Soft Robotics for Human Cooperation and Rehabilitation Research Line, Istituto Italiano di Tecnologia, 16163 Genova, Italy, and also with the Research Center ``Enrico Piaggio'' and the Department of Information Engineering, University of Pisa, 56126 Pisa, Italy.}}%
}

\begin{document}

\maketitle

\begin{abstract}
Articulated soft robots aim to combine strength, motion accuracy, and proficient interaction capabilities in unstructured environments by embedding elastic elements in their actuators, either with fixed stiffness, as in Series Elastic Actuators, or with adjustable stiffness, as in Variable Stiffness Actuators. Model-based control approaches are essential to handle the resulting complex dynamics and ensure accuracy and predictability, but their performance is strongly affected by uncertainties in the elastic torque model, which is often not linear in its parameters, and by the lack of direct joint torque measurements. To address these issues, we propose a composite adaptive backstepping controller in which the uncertain elastic torque is projected onto a functional basis, yielding a linear parameterization suitable for adaptation, and its coefficients are updated online using a link-side momentum residual, thus requiring no joint torque sensors. Stability proofs are provided, and numerical simulations on different classes of elastic actuators demonstrate the effectiveness of the proposed approach. Experimental validation on a five-joint arm actuated by Agonistic–Antagonistic Variable Stiffness Actuators confirms its applicability in real-world scenarios.
\end{abstract}


\section{Introduction} \label{sec:intro}

The next generation of industrial environments is expected to allow humans and robots to work efficiently and collaborate safely in the same shared workspace. In this context, recent research has progressed in dealing with \ac{pHRI} by introducing elastic components to robots, as they provide them with intrinsic safety and dependability, hence reducing the risk of injuries during unexpected collisions. These robotic systems are referred to as soft robots, and they are able to adjust their mechanical stiffness to handle uncertain environments more effectively than traditional rigid systems. Such designs are frequently bio-inspired, aiming to mimic the natural motion and interaction capabilities of humans and animals \cite{della2020soft}. 
Within the broad field of soft robotics, a distinction is made based on the morphology of compliance: while \ac{CSRs} feature the flexibility distributed along their structure, \ac{ASRs} concentrate their compliance within their actuation system.

\begin{figure}[t]
\centering
\includegraphics[width=1\columnwidth]{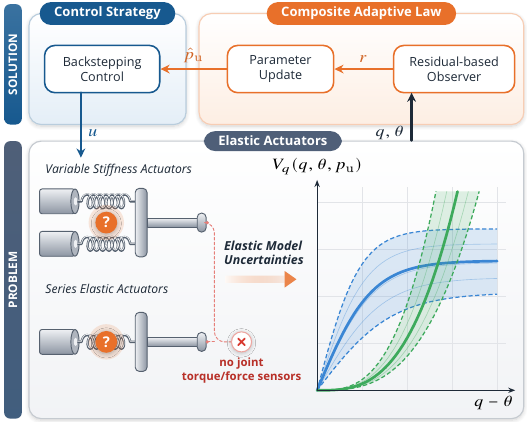}
\caption{Conceptual representation of a compliant joint, where the elastic behaviour is described by a nonlinear and uncertain model.}
\label{fig:fig1}
\end{figure}

In the latter class of robots, the elastic component transmits the torque from the motor to the output shaft. There are two main classes of design solutions based on the application \cite{de2016robots}: the \ac{SEAs} and the \ac{VSAs}, as in Fig.~\ref{fig:elastic_act}. In the former, the output link is connected to only one motor through a spring element with fixed elasticity. In the latter, the mechanical design is equipped with two motors, which allow for separate control of position and stiffness \cite{wolf2015variable}. Within the \ac{VSAs} category, we find two main different mechanical principles. The two motors can be functionally decoupled, where one controls the link position while the other is used as a stiffness-adjuster to modulate the compliance directly, i.e., by changing the spring's preload \cite{vanderborght2013variable}. Alternatively, the two motor movements can be coordinated, and their dynamics are coupled to simultaneously control both joint position and stiffness, namely the \ac{A-A VSAs}, mimicking the co-contraction behavior of biological muscles \cite{grioli2015variable}.

However, the control of \ac{ASRs} is challenging due to elastic torque model uncertainties, which often render standard model-based control strategies less robust in real-world applications \cite{della2017controlling}. These uncertainties arise not only from parametric deviations such as time-varying elasticity of springs, but also from complex unmodeled dynamics. Friction, sensor noise, actuator limitations, signal delays, and mechanical hysteresis within the transmission are difficult to model precisely, yet they can significantly affect the performance of the system. 
While advanced nonlinear techniques have shown theoretical promise in controlling \ac{ASRs}, their physical deployment remains constrained. Many of these strategies, including backstepping and adaptive schemes, rely on online knowledge of the elastic torque acting on the joints. However, \ac{ASRs} are rarely equipped with joint torque sensors, and the torque cannot be reliably inferred from the spring deflection when the elastic model itself is uncertain. As recently pointed out in \cite{pan2024analysis}, this requirement renders many state-of-the-art approaches impractical for real-world systems.

To address these issues, we propose a composite adaptive backstepping control strategy for \ac{ASRs} with uncertain elastic models. The key feature of the proposed approach is a residual-based composite adaptation law, in which the prediction error driving the parameter update is built from a link-side momentum residual rather than from a direct torque measurement. In this way, online adaptation requires only encoder measurements and the link-side dynamic model. This overcomes the need for joint torque sensors, which was identified as the main limitation of backstepping control and on which existing composite adaptive schemes for compliant actuators still rely. In addition, the elastic torque model is projected onto a functional basis, which extends the approach to actuators whose elastic torque is not linearly parameterizable and thus broadens its applicability to a wider class of \ac{ASRs}. The control design applies to both velocity- and torque-controlled actuators and is supported by a Lyapunov-based stability analysis. Numerical validations on different actuator models demonstrate the generality of the approach, while experimental results on a physical \acs{AA VSA} without joint torque sensors confirm its effectiveness in real-world scenarios, showing robust compensation of modeling uncertainties and continuously varying joint stiffness.

The remainder of the paper is organized as follows. Section \ref{sec:soa} provides an overview of the state of the art. Section \ref{sec:prob_def} describes the problem formulation and the contributions. Section \ref{sec:metodology} details the proposed control strategies, along with the proofs of asymptotic stability. Finally, Sections \ref{sec:sim} and \ref{sec:exp} present the numerical and experimental validations, followed by conclusions in Section \ref{sec:conclusion}. 

\section{Related Works} \label{sec:soa}
 Accurate tracking of \ac{ASRs} has attracted significant attention among researchers. A survey of the feedforward and feedback control schemes for a robot with compliant elements is presented in \cite{de2000feedforward}. In  \cite{de2011pd}, the authors propose gravity compensation with proportional and derivative control terms for \ac{ASRs} with linear and non-linear elastic components, providing formal proofs and numerical validation. \cite{de2009nonlinear} presents a feedback linearization strategy for \ac{A-A VSAs} that enables the simultaneous decoupling and accurate tracking of motion and stiffness reference profiles. Moreover, the authors present a collision reaction strategy to rapidly drive the arm away after detecting an impact. This strategy relies on a residual-based method, a numerically robust technique for estimating joint torques based on an accurate dynamic model of
the robot. Originally introduced in \cite{de2006collision} for both rigid manipulators and arms with elastic joints, a modified version of the algorithm is presented in \cite{flacco2011stiffness} that considers the dynamics of the motors. In \cite{gaz2018model}, the version with the link-side dynamics is improved, considering the generalized force acting on the robot end-effector due to its interaction with the environment.

Classical feedback linearization approaches attempt to cancel the entire system dynamics, inherently altering the elastic characteristics of the actuator \cite{della2017controlling}. However, a more recent control approach for compliant actuators is the \ac{ESP} \cite{keppler2018elastic}, which explicitly controls their stiffness and maintains the natural inertial structure of the system unaltered, avoiding the cancellation of the nonlinear dynamics even in closed-loop. \ac{ESP} applies a principle of minimalistic shaping, modifying only the motor dynamics while leaving the physics of the joint unaltered. A specialized version for \ac{A-A VSAs} systems is presented in \cite{mengacci2021elastic}, while in \cite{harder2022simultaneous} the control strategy is oriented for actuators, thus enabling only position control. 

The coupled motor-link dynamics can be addressed within a unified control design in the backstepping approach. In  \cite{petit2015backstepping}, the authors propose the backstepping technique to control a multi-joint variable stiffness robot, introducing a command filter strategy to mitigate the noisy state measurements induced by the high-order system of the actuator with the elastic components.
Another contribution in this direction is presented in  \cite{pan2024analysis} for the \ac{A-A VSAs}. The authors propose a model-based robust command-filtered backstepping control, concluding that the unavailability of direct elastic torque measurements makes this approach impractical for real-world systems, as the performance is significantly degraded by the model uncertainties.

The sensitivity to model uncertainties motivates the exploration of alternative solutions. Among these, model-free approaches have been proposed, such as the \ac{ILC} technique in \cite{pierallini2023iterative}. In \cite{mengacci2021motion}, a torque-based \ac{ILC} is designed to refine the torque needed for the joint position tracking provided by the feedforward component from a rough estimation of the system. Optimization-based techniques also represent a promising solution to mitigate the model uncertainty, as in \cite{chhatoi2023optimal}, where the \ac{DDP} approach is exploited for trajectory optimization of articulated soft robots that can optimize the state trajectory, input torques, and stiffness profile. Similarly, direct methods are used in \cite{consolini2007minimum, zhakatayev2017time} to solve optimal minimum time problems.
Alternatively, an interesting choice is to incorporate the robustness feature starting from the already known model-based approach, as for the \ac{ESP} in \cite{keppler2022robust}.

Moreover, a way to mitigate the uncertain model starting from the available knowledge of the system model is by using adaptive control \cite{slotine1991applied}.
In \cite{zou2025composite}, the authors propose a Composite Adaptive Control based on a Neural Network (NN) to enhance modeling and control, providing formal proof and experimental validation, while in \cite{li2016adaptive}, the model-based composite approach is used for human-robot interaction with series elastic actuators.
An additional contribution, using an NN approach, is \cite{ma2022observer}, where the strategy is included in an adaptive backstepping control. Finally, in \cite{pan2017adaptive}, an Adaptive Command-Filtered Backstepping Control is presented for the \ac{SEAs} system to compensate for the discontinuous friction, providing a Lyapunov-based stability proof and experimental validation using a robot arm powered by a single-link SEA.

\section{Problem Definition} \label{sec:prob_def}
\begin{figure}[t]
\centering
\includegraphics[width=\linewidth]{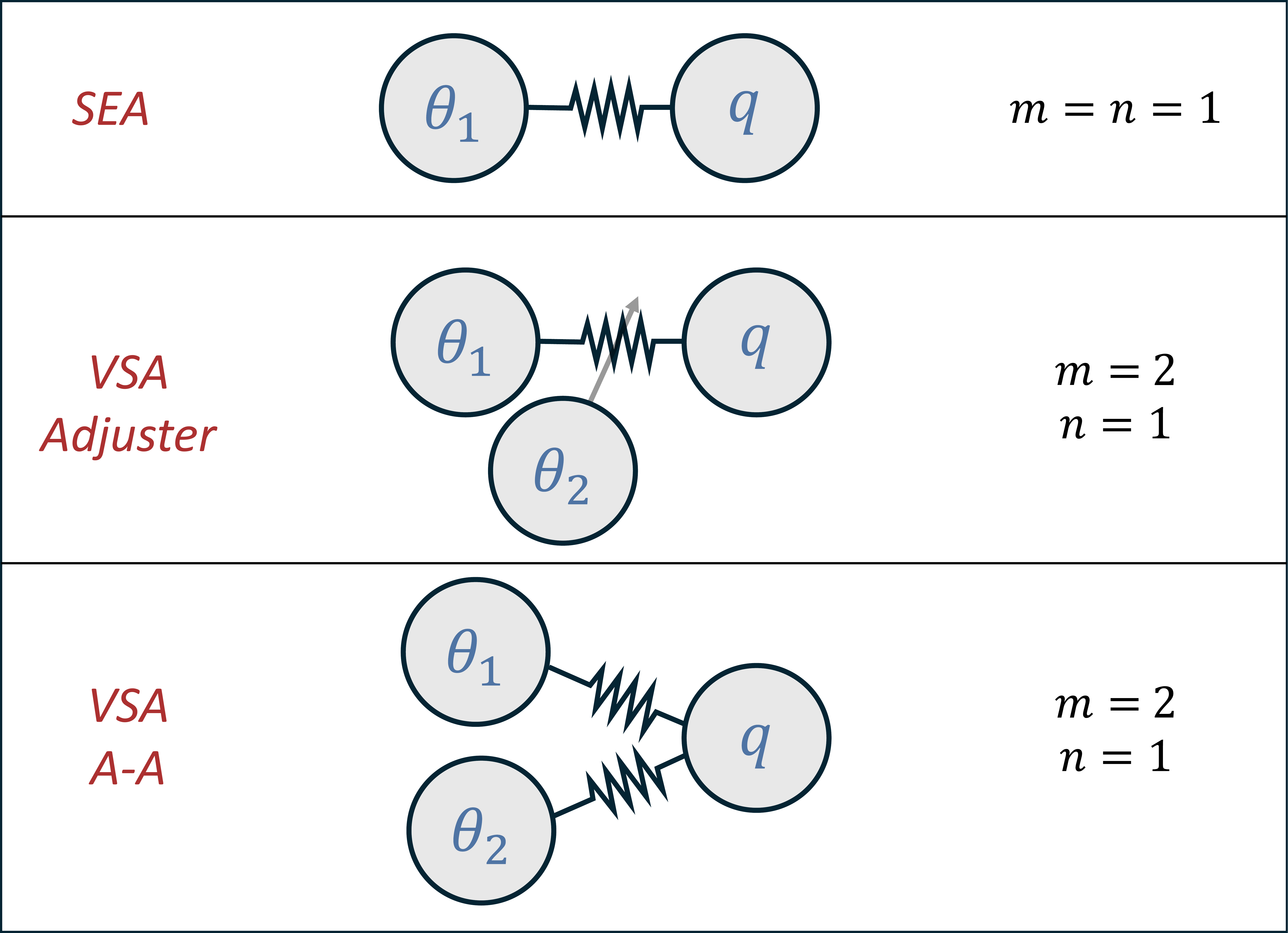}
\caption{The three categories of elastic actuators for \acf{ASRs}: Series Elastic Actuators with a single motor ($m~=~1$), Adjuster Variable Stiffness Actuators with one motor to control position and one to adjust stiffness ($m~=~2$), and Agonist-Antagonist Variable Stiffness Actuators where both motors control position and stiffness simultaneously ($m~=~2$).}
\label{fig:elastic_act}
\end{figure}
\subsection{ASRs Dynamic model}
 The dynamics of a robot whose actuators have elastic transmission components can be written as
\begin{equation}
    \begin{cases}
        B(q)\ddot{q} + C(\dot{q},q)\dot{q} + G(q) + V_q = \tau_{\textnormal{ext}} \\
        \mathcal{I}\ddot{\theta} + D\dot{\theta} - V_{\theta} = \tau_{\textnormal{m}} \, .
    \end{cases}
    \label{eq:general_model}
\end{equation}
Here, $q, \dot{q}, \ddot{q} \in \mathbb{R}^{n}$ denote the position, velocity, and acceleration of the $n$ joints, respectively. $B(q) \in \mathbb{R}^{n \times n}$ is the link-side inertia matrix, $C(q,\dot{q}) \in \mathbb{R}^{n \times n}$ is the Coriolis matrix, and $G(q) \in \mathbb{R}^{n}$ is the gravity vector. 
Furthermore, the vector $\theta \in \mathbb{R}^{m}$ contains the position of the $m$ motors, while $\dot{\theta} \in \mathbb{R}^{m}$ and $\ddot{\theta} \in \mathbb{R}^{m}$ represent the corresponding velocities and accelerations. The constant matrices $\mathcal{I}, D \in \mathbb{R}^{m \times m}$ are, respectively, the inertia and the damping matrix of the motors. The elastic potential is described by $V(q,\theta) \in \mathbb{R}$, thus $V_q = \frac{\partial V(q,\theta)}{\partial q} \in \mathbb{R}^{n}$ and $V_{\theta} = \frac{\partial V(q,\theta)}{\partial \theta} \in \mathbb{R}^{m}$ represent the partial derivatives of the elastic potential with respect to the link and motor positions, respectively.
Finally, the vector $\tau_{\textnormal{m}} \in \mathbb{R}^{m}$ is the motor torque vector, while $\tau_{\textnormal{ext}} = J^T f_{\textnormal{ext}} \in \mathbb{R}^{n}$ is the projection of the external forces $f_{\textnormal{ext}} \in \mathbb{R}^{f}$ into the joint space through the Jacobian $J \in \mathbb{R}^{f \times n}$.

This system formulation is valid for a wide range of \ac{ASRs}, categorized by the class of elastic actuators presented in Fig. \ref{fig:elastic_act}. The first category comprises \ac{SEAs}, where the number of motors matches the number of joints ($m=n$), providing passive compliance through an elastic element. The second category comprises \ac{VSAs}, where the mechanical stiffness can be actively modulated through the addition of a second motor ($m=2n$).
Within this class, Adjuster \ac{VSAs} allocate distinct roles to the actuators: one motor is dedicated on controlling the joint position, while a second motor independently adjusts the stiffness by changing the spring pre-load.
Conversely, a special and highly relevant class of \ac{ASRs} is represented by \ac{A-A VSAs}, where each link is controlled by two motors that simultaneously influence both position and stiffness. 

\subsection{Control Problem}
 A primary objective of generic robotic control architectures is to ensure accurate trajectory tracking. 

In the case of compliant actuators, the regulation of the link position becomes a non-trivial problem due to the uncertain parameters of the elastic model. More precisely, the elastic torque function can be expressed by explicitly highlighting its dependence on uncertain parameters, $p_{\textnormal{u}}$, as $V_q(q, \theta, p_{\textnormal{u}}) $. Consequently, the controller must be robust to parameter uncertainty to guarantee accurate motion.

Moreover, the elastic torque $V_q$ has to be available online. The control design requires it to compute the torque tracking error, and the composite adaptation requires it to build the prediction error between the actual elastic torque and its estimate. 
In the non-adaptive case, $V_q$ must therefore be either computed from an exact elastic model or directly measured. However, most \ac{ASRs} are not equipped with joint torque sensors, since these would increase the cost, weight, and mechanical complexity of the actuator. Nor can $V_q$ be reconstructed from the measured motor-link deflection, as this would require the very elastic model that is uncertain. 
As highlighted in \cite{pan2024analysis}, the lack of direct torque measurements is therefore a major obstacle to the deployment of backstepping-based controllers on real \ac{ASRs}. 
 
Furthermore, while uncertainties affecting link-side dynamics can generally be represented through a linear parameterization with respect to a nonlinear function of the unknown parameters \cite{slotine1991applied}, elastic torque functions do not necessarily satisfy this property. As a result, the design of adaptive control strategies becomes significantly more challenging. 

Additionally, certain classes of compliant actuators do not provide direct torque control; instead, their low-level control interface relies solely on the commanded velocity (or position) of the motors, as in \cite{catalano2011vsa}. In such cases, the control input is restricted to the motor velocity command.

Therefore, this work aims to develop a control strategy designed to fulfill the following objectives:
\begin{itemize}
\item To design an adaptive control law capable of compensating for the unknown parameters in the elastic torque function, $V_q(q, \theta, p_\textnormal{u})$.
\item To design a sensorless torque-tracking strategy. By integrating a link-side residual-based observer into the adaptive law, the proposed framework enables practical implementation on real-world systems without requiring direct joint force/torque measurements.
\item To design an adaptive control law that is fully applicable to complex elastic torque models, effectively overcoming the limitations of systems that do not satisfy the classical linear parameterization property.
\item To formulate the control framework such that it can be directly implemented on physical systems regardless of the actuation interface, whether the actuators are torque-controlled or velocity-controlled.
\end{itemize}

\section{Methodology} \label{sec:metodology}

Starting from the link-side Equation in \eqref{eq:general_model}, considering negligible external forces, i.e., $\tau_{\textnormal{ext}} = 0$, it is trivial to explicitly write the affine form of the system in the error coordinates
\begin{equation}
    \begin{split}
        \begin{bmatrix} \dot{e} \\ \ddot{e} \end{bmatrix} &= \begin{bmatrix} \dot{q}_D - \dot{q} \\ \ddot{q}_D - \ddot{q} \end{bmatrix} \\
        &= \begin{bmatrix} \dot{q}_D - \dot{q} \\ \ddot{q}_D - B^{-1}(-C\dot{q} - G) \end{bmatrix} + \begin{bmatrix} 0 \\ B^{-1} \end{bmatrix}V_q \, ,
    \end{split}
    \label{eq:link-dyn}
\end{equation}
where $e = q_d - q$ is the joint position error, and $\dot{e}$ is its time-derivative.
To initialize the backstepping design, we first assume the elastic torque $V_q$ as a virtual control input. We can ensure accurate trajectory tracking with a virtual controller in the computed-torque fashion \cite{siciliano2009robotics}
\begin{equation}
\label{eq:CT}
    \Gamma = -\big[ B(\ddot{q}_{\textnormal{D}} + K_{\textnormal{v}} \dot{e} + K_{\textnormal{p}} e) + C\dot{q} + G \big] \, ,
\end{equation}
with $\ddot{q}_{\textnormal{D}}$ the desired joint acceleration, and $K_{\textnormal{v}}, K_{\textnormal{p}} \in \mathbb{R}^{n \times n}$, respectively, the derivative and proportional gains. 

To verify tracking error stability, we define the positive-definite candidate Lyapunov function
\begin{equation}
     W_1(e, \dot{e}) = \dfrac{1}{2}\dot{e}^T \dot{e} + \dfrac{1}{2} e^T K_{\textnormal{p}} e \, ,
     \label{eq:W_1}
\end{equation}
whose time derivative under the control law \eqref{eq:CT} simplifies directly to
\begin{equation}
    \dot{W}_1 = -\dot{e}^T K_{\textnormal{v}} \dot{e} \le 0 \, .
    \label{eq:V_dot}
\end{equation}
The corresponding linear closed-loop error dynamics are given by
\begin{equation}
    \ddot{e} + K_{\textnormal{v}}\dot{e} + K_{\textnormal{p}} e = 0 \, .
    \label{eq:error_dynamics}
\end{equation}
Since $K_{\textnormal{p}}$ and $K_{\textnormal{v}}$ are positive definite, the system \eqref{eq:error_dynamics} is globally asymptotically stable, guaranteeing that $\lim_{t \to \infty} e(t) = 0$.

Before detailing the control laws, it is worth outlining the structure of the proposed methodology. Subsections \ref{sec:back_vel} and \ref{sec:back_torque} establish the foundational backstepping formulations required to control actuators with different relative degrees. Building upon this mathematical baseline, the core novelties of our approach are developed in Subsections \ref{sec:composite_bs} and \ref{subsec:filtered_regressor}, which introduce the composite adaptive law to mitigate modeling uncertainties and integrate the residual-based observer to definitively overcome the reliance on physical torque sensors. Finally, Subsection \ref{subsec:taylor_exp} generalizes the strategy to actuators with nonlinearly parameterizable elastic models.

\subsection{Backstepping the Elastic Torque Control on the Motor Velocity Input} \label{sec:back_vel}
Since the elastic torque $V_q$ is not the direct control input of our system, we are naturally motivated to employ a backstepping strategy.
Suppose that the control input of each elastic joint of the robot is the motor velocity command 
\begin{equation}
u_{\dot{\theta}}~=~\dot{\theta} \, ,
\end{equation}
which corresponds to a relative degree of $3$ from the input to the link position.

Assuming the parameters $p_u$ to be fixed or slowly variable, the time derivative of the elastic torque $V_q$ can be generally written as
\begin{equation}
        \dot{V}_{q}(q, \theta, p_{\textnormal{u}}) = \frac{\partial V_q(q, \theta, p_{\textnormal{u}})}{\partial q} \dot{q} + \frac{\partial V_q(q, \theta, p_{\textnormal{u}})}{\partial \theta} \dot{\theta}  \, .
    \label{eq:tau_el_dyn}
\end{equation}
The full system dynamics in cascade form is
\begin{equation}
    \begin{cases}
        \dot{x}_1 = f(x_1) + g(x_1)x_2 \\
        \dot{x}_2 = h(x_1,x_2) + l(x_1,x_2)u_{\dot{\theta}} \, ,
    \end{cases}
    \label{eq:backstepping_dyn}
\end{equation}
where
\begin{equation}
    x_1 = \begin{bmatrix} e \\ \dot{e} \end{bmatrix} 
\end{equation}
\begin{equation}
    x_2 = V_q(q, \theta, p_{\textnormal{u}}) \, ,
\end{equation}
and $f(x_1)$, $g(x_1)$, $h(x_1,x_2)$, and $l(x_1,x_2)$ are easily derived from \eqref{eq:link-dyn} and \eqref{eq:tau_el_dyn}.

The backstepping control law  \cite{krstic1995nonlinear} for the presented system is given by
\begin{equation}
    \begin{cases}
        \Gamma = -\big[ B(\ddot{q}_\textnormal{D} + K_{\textnormal{v}} \dot{e} + K_{\textnormal{p}} e) + C\dot{q} + G \big]  \\[1ex]
        v = \dot{\Gamma} + K_2^{-1} \beta e_{\tau} - K_2^{-1} g(x_1)^T W_{1, x_1}^T \\[1ex]
        u_{\dot{\theta}} = l(x_1, x_2)^{-1}(v - h(x_1, x_2)) \, , 
    \end{cases}
     \label{eq: BS control law}
\end{equation}
where the $\Gamma$ is the \emph{virtual elastic torque control input}, 
$\dot{\Gamma} = \dot{\Gamma}(\dot{\ddot{q}}_{\textnormal{D}}, \ddot{q}_{\textnormal{D}}, \dot{q}_{\textnormal{D}}, \ddot{q}, \dot{q}, q)$ is its time-derivative, 
$e_{\tau} = \Gamma - x_2$ is the associated tracking error, the matrices $K_2, \beta \in \mathbb{R}^{n \times n}$ are two positive definite control gains, and
\begin{equation}
    W_{1,x_1} \triangleq \frac{\partial W_1}{\partial x_1} = \begin{bmatrix}
        K_{\textnormal{p}} e & \dot{e}
    \end{bmatrix} \, .
\end{equation}

\begin{lemma}
\label{lemma:lm1}
The control law~\eqref{eq: BS control law}, applied to the system~\eqref{eq:general_model} and with direct control of the motor velocity $u_{\dot{\theta}}$, guarantees the global asymptotic convergence to zero of the position and velocity tracking errors, i.e., $\lim_{t \to \infty} e(t) = 0$ and $\lim_{t \to \infty} \dot{e}(t) = 0$, and ensures that the state $x_2$ tracks the virtual control input $\Gamma$, i.e., $\lim_{t \to \infty} e_{\tau}(t) = 0$.
\end{lemma}
\begin{proof}
\label{prf:BS}
Consider the candidate Lyapunov function:
\begin{equation}
    W_2(x_1, x_2) = W_1(x_1) + \frac{1}{2} e_\tau^T K_2 e_\tau \, ,
    \label{eq:w2_init}
\end{equation}
    where $e_\tau = \Gamma - x_2$ represents the elastic torque tracking error and $K_2 > 0$ is a positive definite gain matrix. Taking the time derivative of $W_2$ under the control law~\eqref{eq: BS control law} yields:
\begin{equation}
    \dot{W}_2 = -\dot{e}^T K_v \dot{e} - e_\tau^T \beta e_\tau \le 0
\end{equation}
    which guarantees the asymptotic stability of the closed-loop system state $(e, \dot{e}, e_\tau)$. For full algebraic derivations, see Appendix~\ref{app:lemma1and2_proof}. 
\end{proof}

This type of control is already applicable to a wide range of systems, including \cite{catalano2011vsa}.

\subsection{Backstepping the Elastic Torque Control on the Motor Torque Input} \label{sec:back_torque}
Several of those actuators that do not fit in the previous category can be controlled by acting on the torques of their motors
\begin{equation}
     u_\tau~=~\tau_\textnormal{m}\,,
\end{equation}
resulting in a system with relative degree of $4$. 

Consequently, we differentiate the motor velocity $\dot{\theta}$, which is now represented by the state variable $x_3$
instead of the input. 
From Eq.~\eqref{eq:general_model}, the motor dynamics can be expressed by inverting the system model as 
\begin{equation}
     \ddot{\theta}  = \mathcal{I}^{-1}(- D\dot{\theta} + V_{\theta}) + \mathcal{I}^{-1} \tau_{\textnormal{m}}
     \label{eq:motor_dyn}
\end{equation}
The complete system dynamics can be written as
\begin{equation}
    \begin{cases}
        \dot{x}_1 = f(x_1) + g(x_1)x_2 \\
        \dot{x}_2 = h(x_1,x_2) + l(x_1,x_2)x_3 \\
        \dot{x}_3 = w(x_2,x_3) + z(x_3)u_\tau\, .
    \end{cases}
    \label{eq:backstepping_dyn3}
\end{equation}
Notice that, once again, the system is in cascade form, where we augment the previous system with the dynamics of $x_3$, where
\begin{equation}
    x_3 = \dot{\theta} \, , 
\end{equation}
and $w(x_2,x_3)$ and $z(x_3)$ are easily derived by Eq.~\eqref{eq:motor_dyn}.
 
Extending the control law in Eq.~\eqref{eq: BS control law}, the backstepping control is
\begin{equation}
    \begin{cases}
        \gamma = \dot{u}_{\dot{\theta}} + K_3^{-1} \alpha e_{\dot{\theta}} - K_3^{-1} l^T W_{2, x_2}^T \\[1ex]
        u_\tau = z(x_3)^{-1}(\gamma -  w(x_2,x_3)) \, , 
    \end{cases}
     \label{eq: BS control law - degree3}
\end{equation}
where $u_{\dot{\theta}}$ is now considered as the \emph{virtual motor velocity input},  $\dot{u}_{\dot{\theta}} = \dot{u}_{\dot{\theta}}(\ddot{\ddot{q}}_{\textnormal{D}},\dot{\ddot{q}}_{\textnormal{D}}, \ddot{q}_{\textnormal{D}}, \dot{q}_{\textnormal{D}}, \dddot{q}, \ddot{q}, \dot{q}, q, \dot{V}_q, V_q)$ is its time derivatives, and its error is $e_{\dot{\theta}}$.
The control gains matrices are $K_3, \alpha \in \mathbb{R}^{m \times m}$, while 
\begin{equation}
    W_{2, x_2} \triangleq \frac{\partial W_2}{\partial x_2} =- K_2 e_{\tau} \, .
\end{equation}

\begin{lemma}
\label{lemma:lm2}
The control law obtained from the combination of Eq.~\eqref{eq: BS control law} and Eq.~\eqref{eq: BS control law - degree3}, when applied to system~\eqref{eq:general_model} with motor torque $\tau_m$ as the control input, guarantees the global asymptotic convergence of the position and velocity tracking errors, i.e., $\lim_{t \to \infty} e(t) = 0$ and
$\lim_{t \to \infty} \dot{e}(t) = 0$, and it ensures that the state $x_2$ asymptotically tracks the virtual control input $\Gamma$, $\lim_{t \to \infty} e_{\tau}(t) = 0$,
and that the state $x_3$ asymptotically tracks the desired motor velocity $\dot{\theta}_d$,
$\lim_{t \to \infty} e_{\dot{\theta}}(t) = 0$.
\end{lemma}
\begin{proof}
\label{prf:BS_3}
Consider the candidate Lyapunov function:
\begin{equation}
    W_3(x_1, x_2, x_3) = W_2(x_1, x_2) + \frac{1}{2} e_{\dot{\theta}}^T K_3 e_{\dot{\theta}} \, ,
    \label{eq:w3_init}
\end{equation}
    where $e_{\dot{\theta}}$ represents the motor velocity tracking error and $K_3 > 0$ is a positive definite gain matrix. Taking the time derivative of $W_3$ under the proposed control law yields:
\begin{equation}
    \dot{W}_3 = -\dot{e}^T K_v \dot{e} - e_\tau^T \beta e_\tau - e_{\dot{\theta}}^T \alpha e_{\dot{\theta}} \le 0
\end{equation}
    which guarantees the asymptotic stability of the closed-loop system state $(e, \dot{e}, e_\tau, e_{\dot{\theta}})$. For full algebraic derivations, see Appendix~\ref{app:lemma1and2_proof}.
\end{proof}

Practical considerations can be made for the implementation of the backstepping control for the third-order strategy. The high-order derivatives of the signals, such as $q, q_{\textnormal{d}}$, and of the matrix of the link-side dynamics can be managed thanks the \emph{command-filtered backstepping} strategy, as proposed originally in \cite{farrell2009command} to filter the complex derivation of the control laws, and in \cite{petit2015backstepping} to filter also the measurement noise.

\subsection{Composite Adaptive Backstepping Control} \label{sec:composite_bs}
\begin{figure}[t]
\centering
\includegraphics[width=\linewidth]{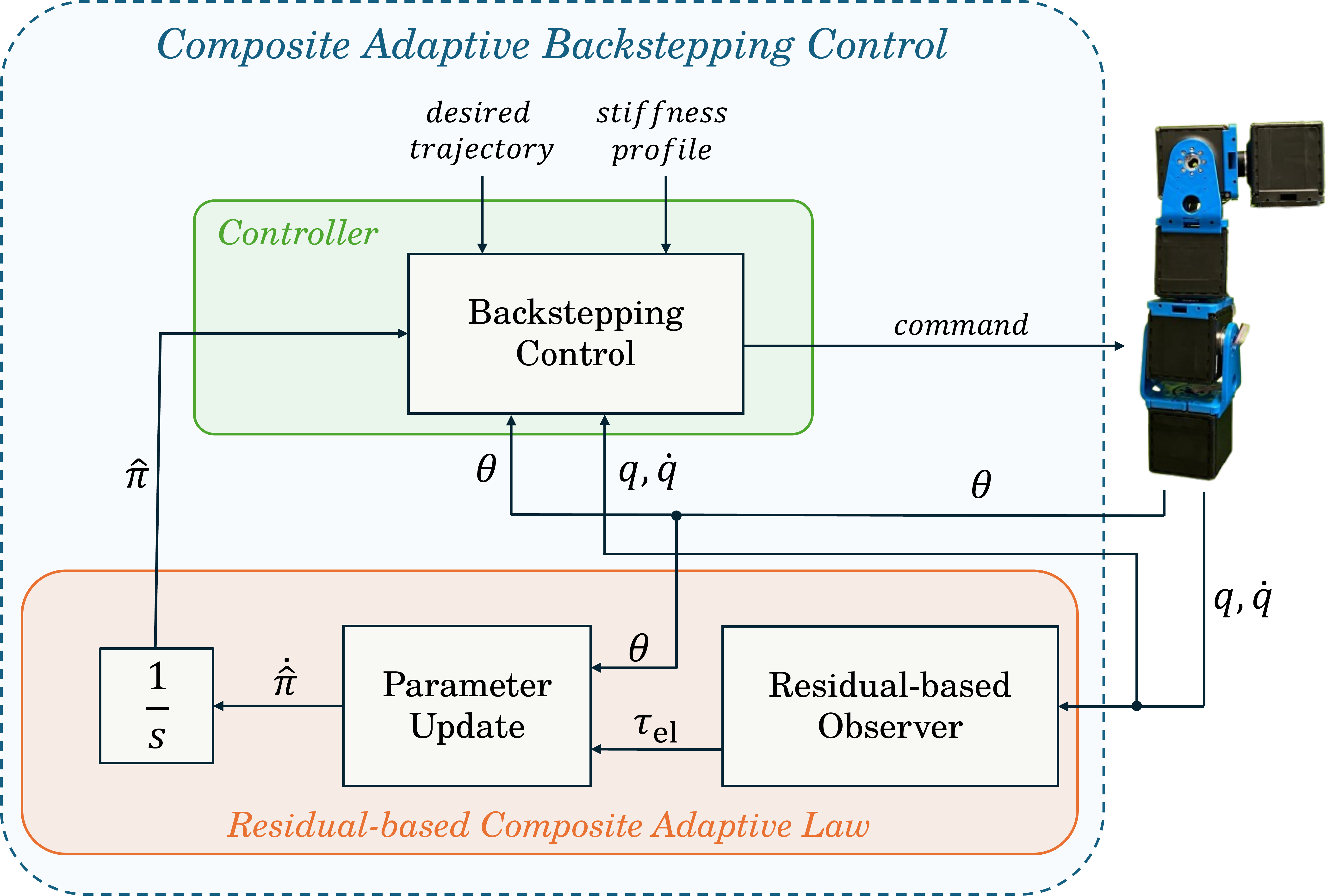} 
    \caption{The Adaptive Backstepping Control scheme. Combining the effectiveness of the backstepping control with the online parameter identification through the adaptive strategy.}
    \label{fig:adaptive_res}
\end{figure}
 Backstepping control is not intrinsically robust to model uncertainties, and the elastic parameters can vary over time. Offline identification can improve the tracking performance of the controller, but it does not capture the time-variant behaviour of the system parameters, nor ensure robustness of the controller behaviour. 

In order to improve the robustness of the controller, we extend the presented backstepping controller with its composite adaptive version, where the elastic parameters are updated based on the system behavior observed online.
The main idea is to define a parameter update law that improves the control performance of nonlinear dynamic systems over time in the presence of uncertainties on the elastic torque parameters.

As in the standard formulation of the adaptive controller \cite{slotine1991applied}, we assume the torque is linearly parametrized with respect to a parameter vector
\begin{equation}
V_{q}(q, \theta, p_{\textnormal{u}}) = Y(q, \theta) \, \pi(p_{\textnormal{u}})
\label{eq:linear_param}
\end{equation}
where $Y \in \mathbb{R}^{n \times p}$ is the regressor matrix which depends on the system states $q, \theta$, and $\pi  \in \mathbb{R}^{p}$ is the vector of the unknown parameters $p_{u}$ that we want to update online. 

We can maintain the same control law formulation of~\eqref{eq: BS control law} and \eqref{eq: BS control law - degree3}, adding the following composite adaptive law
\begin{equation}
u_{\pi} = R^{-1} Y^T \Big(g^T W_{1, x_1}^T + K_\textnormal{t}(V_q - \hat{V}_q)\Big)\, ,
\label{eq:adaptation_law_ABS}
\end{equation}
where $\hat{V}_q$ is the estimated elastic torque depending on estimated parameters, i.e., $\hat{V}_q = Y \hat{\pi}$. Note that the term $V_q - \hat{V}_q = Y\tilde{\pi}$ represents the elastic torque estimation error, where we define the error of estimated parameters as 
\begin{equation}
    \tilde{\pi} = \pi - \hat{\pi}
    \label{eq:def_est_err}
\end{equation}
The parameter update law adopts a composite adaptive structure \cite{slotine1989composite, guo2023composite}. The first term drives parameter adaptation based on the tracking error, while the second is driven by the error between the actual elastic torque and its estimate. The former ensures convergence of the tracking error under parametric uncertainties in the model, whereas the latter helps the estimation of the parameters in terms of accuracy and convergence velocity.

Notably, the next result is valid in general both for second- and third-order backstepping designs, with no differences in terms of the theoretical framework. 

\begin{theorem}
\label{th:th2}
The control law obtained from the combination of Eq.~\eqref{eq: BS control law} and Eq.~\eqref{eq: BS control law - degree3}, and the adaptive law~\eqref{eq:adaptation_law_ABS}, applied to the system~\eqref{eq:general_model}, guarantees the global asymptotic convergence to zero of the position and velocity tracking errors, i.e., $\lim_{t \to \infty} e(t) = 0$ and $\lim_{t \to \infty} \dot{e}(t) = 0$, and ensures that the state $x_2$ tracks the virtual control input $\Gamma$, i.e., $\lim_{t \to \infty} e_{\tau}(t) = 0$. Finally, the parameter estimation error derivative converges to zero, meaning $\lim_{t \to \infty} \dot{\tilde{\pi}}(t) = 0$.
\end{theorem}
\begin{proof}
\label{proof:ABS}
The defined Lyapunov function $W_{\textnormal{A}}(x_1, x_2, x_3, \tilde{\pi})$ is given by
\begin{equation}
    W_{3, \textnormal{A}} = W_1 + \dfrac{1}{2}e_{\tau}^T K_2 e_{\tau} + \dfrac{1}{2}e_{\dot{\theta}}^T K_3 e_{\dot{\theta}}
    + \frac{1}{2} \tilde{\pi}^T R \tilde{\pi} \ ,
\label{eq:lambda_ABS}
\end{equation}
where the term $\frac{1}{2} \tilde{\pi}^T R \tilde{\pi}$ takes into account the estimation error of the parameters, defined as in Eq~\eqref{eq:def_est_err}, and $R \in \mathbb{R}^{p \times p}$ is a strictly positive definite gain matrix that defines the weights of the parameter estimation error. Its derivative is given by
\begin{equation}
\dot{W}_{3, \textnormal{A}} = \dot{W}_3 + \tilde{\pi}^T R \dot{\tilde{\pi}} \, . 
\label{eq:Lambda_dot_ABS}
\end{equation}
Recalling that ${x_2} = Y(\tilde{\pi} + \hat{\pi})$, it is possible to explicitly write 
\begin{align}
    \dot{W}_{3, \textnormal{A}} &= W_{1,x_1}(f + g\,x_2)
    + e_{\tau}^T K_2 \dot{e}_{\tau}
    + e_{\dot{\theta}}^T K_3 \dot{e}_{\dot{\theta}}
    + \tilde{\pi}^T R \dot{\tilde{\pi}} \nonumber \\
    &= W_{1,x_1}(f + g\,Y\hat{\pi})
    + W_{1,x_1}g\,Y\tilde{\pi}
    + e_{\tau}^T K_2 \dot{e}_{\tau} \nonumber \\
    &\quad + e_{\dot{\theta}}^T K_3 \dot{e}_{\dot{\theta}}
    + \tilde{\pi}^T R \dot{\tilde{\pi}} \, .
\end{align}
The term $W_{1, x_1}(f + g\,Y\hat{\pi})$ can be decompose as,
\begin{equation}
    W_{1, x_1}(f + g\,Y\hat{\pi}) = W_{1, x_1}(f + g \Gamma) - W_{1, x_1} g (\Gamma - \,Y\hat{\pi}) \, ,
\end{equation}
while $W_{1, x_1}g\,Y\tilde{\pi}$ represents the residual error injected by the model uncertainties.

Following the same steps provided in the Proof of \cref{lemma:lm2} in Appendix~\ref{app:lemma1and2_proof}, the Lyapunov function derivative~\eqref{eq:Lambda_dot_ABS} can be rewritten as
\begin{equation}
\begin{aligned}
\dot{W}_{3, \textnormal{A}} = -\dot{e}^T K_{\textnormal{v}} \dot{e} - e_{\tau}^T \beta e_{\tau} - e_{\dot{\theta}}^T \alpha e_{\dot{\theta}} + W_{1, x_1} g\,Y \tilde{\pi} - \tilde{\pi}^T R u_{\pi} \ ,
\end{aligned}
\label{eq:final_lambda_dot_ABS}
\end{equation}
where we define $ u_{\pi} = \dot{\hat{\pi}} = - \dot{\tilde{\pi}}$.
Choosing the adaptive law as in \eqref{eq:adaptation_law_ABS}, we obtain
\begin{equation}
      \dot{W}_{3, \textnormal{A}} = -\dot{e}^T K_{\textnormal{v}} \dot{e} - e_{\tau}^T \beta e_{\tau} - e_{\dot{\theta}}^T \alpha e_{\dot{\theta}} - \tilde{x}_2^T K_\textnormal{t} \tilde{x}_2\, ,
\end{equation}
where $\tilde{x}_2 = x_2 - \hat{x}_2 = Y\tilde{\pi}$.
Here, $\dot{W}_{3, \textnormal{A}}$ becomes semi-definite negative, i.e., $\dot{W}_{3, \textnormal{A}} \leq 0$, in the error coordinates $(e, \dot{e}, e_{\tau},  e_{\dot{\theta}}, \tilde{\pi})$. With the same consideration made for the previous demonstrations, we can conclude about the convergence of $e$, $\dot{e}$, $e_{\tau}$, $e_{\dot{\theta}}$, and $\tilde{\pi}$.
Notably, as standard in adaptive control, the convergence of the parameter estimation error $\tilde{\pi}$ to zero is guaranteed only if the regressor $Y$ satisfies a \ac{PE} condition. Otherwise, $\dot{\tilde{\pi}}$ will reach a constant value.
\end{proof}

For the sake of brevity, the proof is presented only for the motor torque control case. The adaptive extension follows directly by considering the Lyapunov function $ W_{2, \textnormal{A}} = W_2
    + \frac{1}{2} \tilde{\pi}^T R \tilde{\pi}$ and repeating the same derivation steps (in absence of term $\frac{1}{2}e_{\dot{\theta}}^T K_3 e_{\dot{\theta}}$ ); hence, it is omitted and left to the interested reader. 

Finally, when the parameters of the elastic torque function are uncertain, the dynamics of the elastic model become
\begin{equation}
        \dot{V}_{q}(q, \theta, \hat{\pi}) = \frac{\partial V_q(q, \theta, \hat{\pi})}{\partial q} \dot{q} + \frac{\partial V_q(q, \theta, \hat{\pi})}{\partial \theta} \dot{\theta} + \frac{\partial V_q(q, \theta, \hat{\pi})}{\partial \hat{\pi}} \dot{\hat{\pi}}  \, ,
\end{equation}
where the $\dot{\hat{\pi}}$ evolution is controlled by the adaptive law, and $\frac{\partial V_q(q, \theta, \hat{\pi})}{\partial \hat{\pi}}$ is equal to the regressor $Y$.
This means that, while the control structure remains invariant, the term $\frac{\partial V_q(q, \theta, \hat{\pi})}{\partial \hat{\pi}} \dot{\hat{\pi}}$ has to be included in the elastic model inversion of the controller in Eq.~\eqref{eq: BS control law}.

\subsection{Extension to Force/Torque Sensorless Systems}
\label{subsec:filtered_regressor}
 In the absence of a direct measure of the torque, some accurate algorithms exist to predict it, such as the \emph{residual method}.
The residual method \cite{de2006collision, gaz2018model} is a numerically robust technique to estimate torques acting on the robot joints without requiring direct force sensing along the manipulator structure.
The original formulation accounts for an end-effector interaction with the external environment by assuming that it is directly measured via a force/torque sensor. 
In our context, the external forces are neglected, allowing a direct estimation of the elastic torque $\tau_{\textnormal{el}}$ acting on the output shaft.

Following the model-based residual approach, the residual vector $r \in \mathbb{R}^n$ is defined by monitoring the generalized momentum $p = M(q)\dot{q}$ of the robot obtaining
\begin{equation}
r(t) = - a \Big[ B(q)\dot{q} + \int_0^t 
 G(q) - \dfrac{1}{2}\dot{q}^{T}\dfrac{\partial B(q)}{\partial q}\dot{q} + r(s) ds \Big]  \, ,
\end{equation}
where $a \in \mathbb{R}^{n \times n}$ is a positive definite diagonal gain matrix and $r(0)=0$. Using the properties of the Christoffel's symbols ($\dot{B}(q) - 2C(q, \dot{q})$ is skew-symmetric), and considering the link-side dynamics in Eq.~\eqref{eq:general_model}, the residual satisfies the following first-order dynamics
\begin{equation}
    \dot{r} = a (V_q - r)\ .
\end{equation}
This shows that the residual behaves as a stable low-pass filter of the elastic torque with a time constant determined by the gain $a$
\begin{equation}
    r = \dfrac{a}{s + a} V_q \,
    \label{eq:lawpassfilter}
\end{equation}
In the presence of constant elastic torques, the residual exponentially converges to the true value $r(t) \to V_q$. Therefore, for sufficiently large gains $a$, it is common to approximate
$r \simeq V_q$, making the residual a direct estimate of the elastic torque.

Since this method acts as a low-pass filter of the elastic torque, as described in \eqref{eq:lawpassfilter}, we introduce the filtered regressor $Y_{\textnormal{F}}$ as
\begin{equation}
Y_{\textnormal{F}} = \frac{a}{s + a} Y \, , 
\end{equation}
where $a$ takes the same value as in \eqref{eq:lawpassfilter}.
Using the filtered regressor, the parameter update law \eqref{eq:adaptation_law_ABS} becomes
\begin{equation}
u_{\pi} = R^{-1} Y^T g^T W_{1, x_1}^T + R^{-1} Y_{\textnormal{F}}^T K_\textnormal{t}(r - Y_{\textnormal{F}}\hat{\pi}) , 
\label{eq:filtered_adaptation_law_ABS}
\end{equation}
where the right-hand side can be rewritten as $R^{-1} Y_{\textnormal{F}}^T K_\textnormal{t} Y_{\textnormal{F}} \tilde{\pi}$. Notably, this modification does not affect the conclusions of Theorem~\ref{th:th2}, as it preserves the structure of $\dot{\Gamma}$ when using the filtered regressor.

Finally, this consideration can also be extended to the case in which the torque measurements are filtered before being used in the adaptation law.

\subsection{Extension to Elastic Models not Linear in Parameters}
\label{subsec:taylor_exp}
In the literature, not all elastic joints exhibit an elastic model which is linear w.r.t. its parameters, as in Eq.~\eqref{eq:linear_param}.
Some examples are reported in \cite{catalano2011vsa, palli2007feedback, schiavi2008vsa}. 
However, for several such systems, we can find an equivalent parameter-linear expression of their elastic torque function through expansion on a suitable functional basis, and achieve a reasonable approximation via truncation to some degree.
This enables the application of our control strategy.

The polynomial expansion w.r.t. the motor-link deflection $ \phi~=~q~-~\theta $, about a suitable operating point $\phi_0$, approximates fairly well the elastic model of many \ac{VSAs}, even when truncating just after a few ($N$) coefficients.
That yields
\begin{equation}
    V_q(\phi, p_u) = \sum_{i=0}^{N} \frac{1}{i!} \frac{\partial^i V_q}{\partial \phi^i} \Big|_{(\phi_0, p_u)} (\phi - \phi_0)^i + o\big((\phi - \phi_0)^N\big) \, ,
\end{equation}
ensuring the possibility of writing the regressor and the vector of nonlinear functions of the uncertain parameters. 
Indeed, the regressor can be written as 
\begin{equation}
Y(\phi) = \begin{bmatrix} 1 & (\phi - \phi_0) & (\phi - \phi_0)^2 & \cdots & (\phi - \phi_0)^N \end{bmatrix} \, , 
\label{eq:regressor_vector}
\end{equation}
while the vector $\pi(p_u)$ is defined as the collection of the first $N+1$ polynomial coefficients of $V_q(\phi,p_u)$ with respect to $\phi$, evaluated at $(\phi_0,p_u)$, namely
\begin{equation}
\pi(p_u)=
\begin{bmatrix}
\dfrac{1}{i!}
\left.
\dfrac{\partial^i V_q}{\partial\phi^i}
\right|_{(\phi_0,p_u)}
\end{bmatrix}_{i=0}^{N} \, .
\label{eq:parameter_vector}
\end{equation}

Finally, by grouping the higher-order terms of the polynomial expansion into a single residual component, the complete regression model can be explicitly formulated as
\begin{equation}
V_q(\phi, p_{\textnormal{u}}) = Y(\phi) \, \pi(p_{u}) + \varepsilon
\label{eq:linear_param_with_error}
\end{equation}
where $\varepsilon = o\big((\phi - \phi_0)^N\big)$ represents the truncation error.

The finite-order functional approximation introduces a truncation residual $\varepsilon$ whose magnitude can be bounded over a compact operating domain under suitable smoothness assumptions. The treatment of such approximation errors in adaptive control has been extensively investigated. In~\cite{sanner1991gaussian}, the approximation error of a finite network expansion is treated as a bounded disturbance on a compact set, and practical tracking bounds are established by means of a robust modification of the adaptation law. More recently, \cite{boffi2022nonparametric} derived tracking guarantees for adaptive controllers based on nonparametric function approximation, explicitly accounting for the resulting approximation error. More generally, robust modifications of the adaptation law, such as dead-zone, $\sigma$-modification, or parameter projection, are well-established tools to preserve boundedness of the closed-loop signals in the presence of bounded unmodeled terms~\cite{ioannou2012robust, slotine1991applied}. Extending these results to the present composite adaptive backstepping formulation is beyond the scope of this paper. Instead, the numerical and experimental results presented in Sections~\ref{sec:sim} and~\ref{sec:exp} demonstrate the effectiveness of the proposed controller over the investigated operating conditions, despite the finite-order approximation of the elastic torque.

\section{Numerical Validation} \label{sec:sim}
The proposed composite adaptive backstepping controller is numerically validated on three different elastic actuator models within the class of \ac{ASRs}, namely a \ac{SEA}, an \ac{A VSA}, and an \ac{AA VSA}, in order to underline the generalizability of the approach. The \ac{SEA} model is based on the formulation presented in \cite{pratt1995series}, while the \ac{A VSA} and \ac{AA VSA} models are based on the CompAct-VSA proposed in \cite{tsagarakis2011new} and the VSA-II proposed in \cite{schiavi2008vsa}, respectively. The corresponding actuator models used and their parametrizations are detailed in Appendix~\ref{app:models_sim}.

\subsection{Simulations Setup}
For each actuator, three different simulation conditions are considered. First, a non-adaptive backstepping strategy as described in sections \ref{sec:back_vel} and \ref{sec:back_torque} is examined, in which the model is assumed perfectly known, representing the ground truth. Second, the same controller is evaluated but in the presence of a $20 \%$ error in the nominal values of $p_{u}$ to test the sensitivity of the non-adaptive backstepping approach to elastic-model uncertainties. Finally, the proposed composite adaptation law described in \ref{sec:composite_bs} is used and initialized with the same $20 \%$ parameter mismatch. Since the design objective is the tracking of the link state, the primary metrics consistently considered across all simulations are the position error $e_q$ and the velocity error $e_{\dot{q}}$,  reported as \ac{RMSE} and maximum absolute error over the whole run and visualized in the corresponding tracking-error plots. Additionally, for the composite adaptive backstepping controller, the last $30\%$ of the simulation is considered in order to distinguish the initial adaptation transient from the long-term tracking performance. Moreover, the elastic torque estimation error $e_{\tau}$ is included as a secondary metric to assess the effect of the elastic-model uncertainties on the realization of the virtual control input. The simulations are performed with both the third- and fourth-order relative degree backstepping for all three actuator models. Metrics' numerical values are reported in Table~\ref{tab:numerical_performance} to quantitatively support the analysis. However, for the sake of space, the reported plots consider only one representative formulation for each model: a third-order formulation is employed for the \ac{SEA}, while a fourth-order formulation is used for both the \ac{A VSA} and the \ac{AA VSA}.

\begin{figure}[h!]
    \centering
    \begin{subfigure}[b]{0.8\linewidth}
        \centering
        \includegraphics[width=\linewidth]{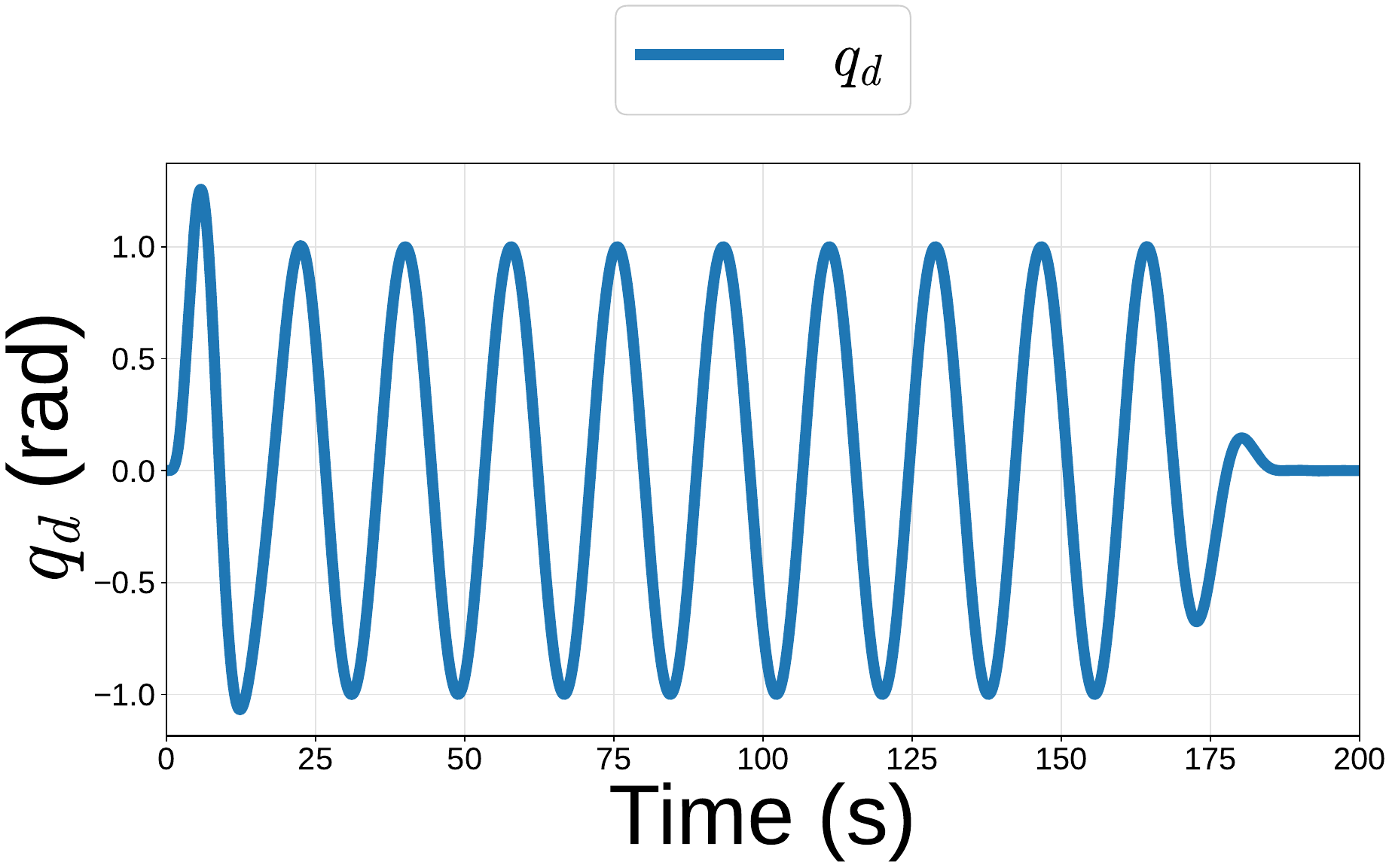}
        \caption{Position}
        \label{fig:desired_pos}
    \end{subfigure}
    \vspace{0.5em}
    \begin{subfigure}[b]{0.8\linewidth}
        \centering
        \includegraphics[width=\linewidth]{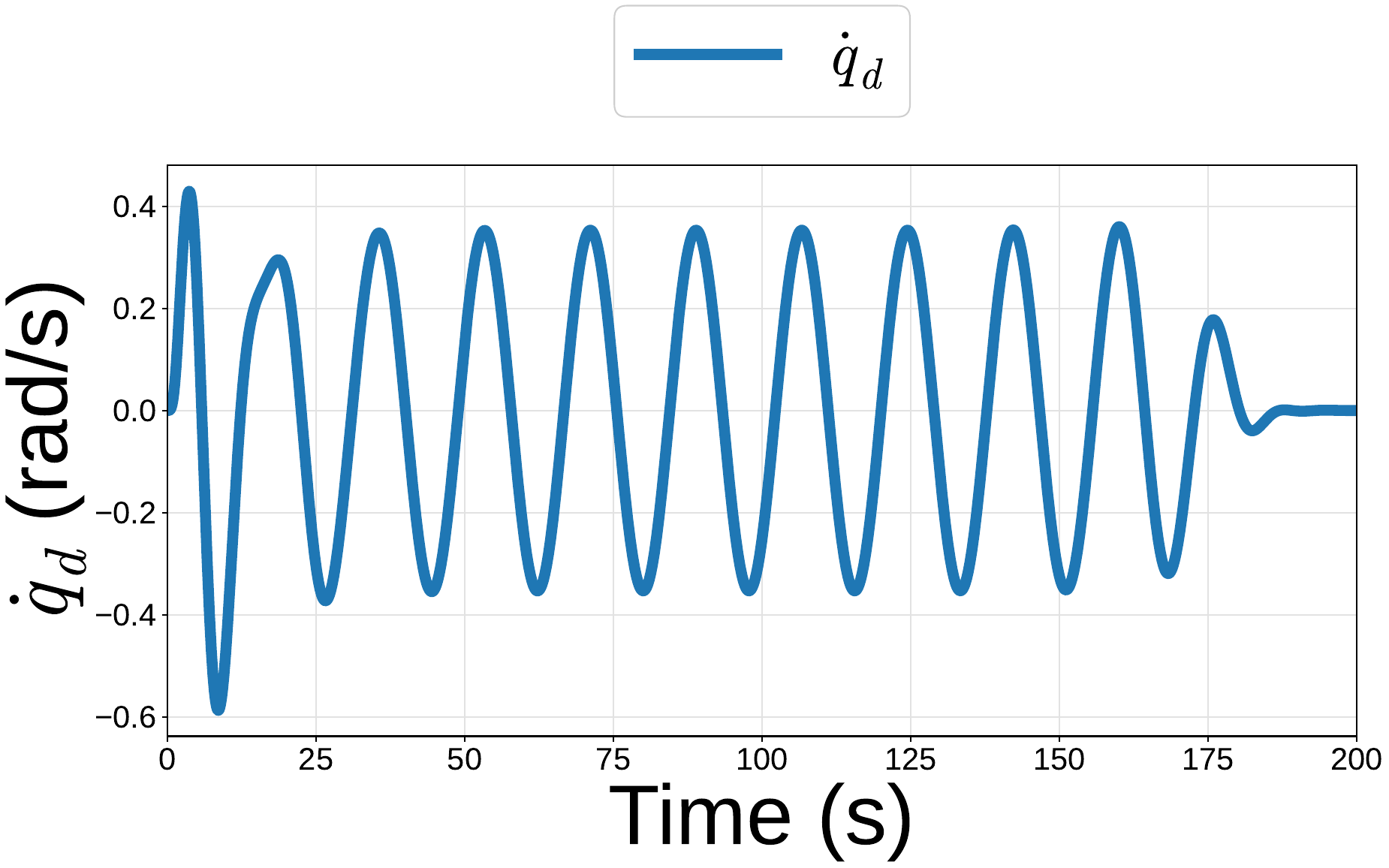} 
        \caption{Velocity}
        \label{fig:desired_vel}
    \end{subfigure}
    \caption{Minimum-snap desired trajectories used for the link-side reference profiles: (a) position and (b) velocity.}
    \label{fig:desired_trajectory}
\end{figure}

All simulations are implemented in MATLAB using the same link-side mechanical model, consisting of a homogeneous and symmetric pendulum link with mass $m = 1\,\mathrm{kg}$ and centre-of-mass distance $l = 0.5\,\mathrm{m}$, as well as the same minimum-snap trajectory at the link-side, ensuring the four-times differentiability of the reference, as shown in Fig.~\ref{fig:desired_trajectory}, which reports the desired position and velocity trajectories. Each simulation is performed for a total time of $200\,\mathrm{s}$ with a fixed step of $\Delta t = 1\,\mathrm{ms}$. 

%


%
\begin{figure*}[htbp]
    \centering

    \begin{subfigure}[b]{0.32\textwidth}
        \centering
        \includegraphics[width=\linewidth]{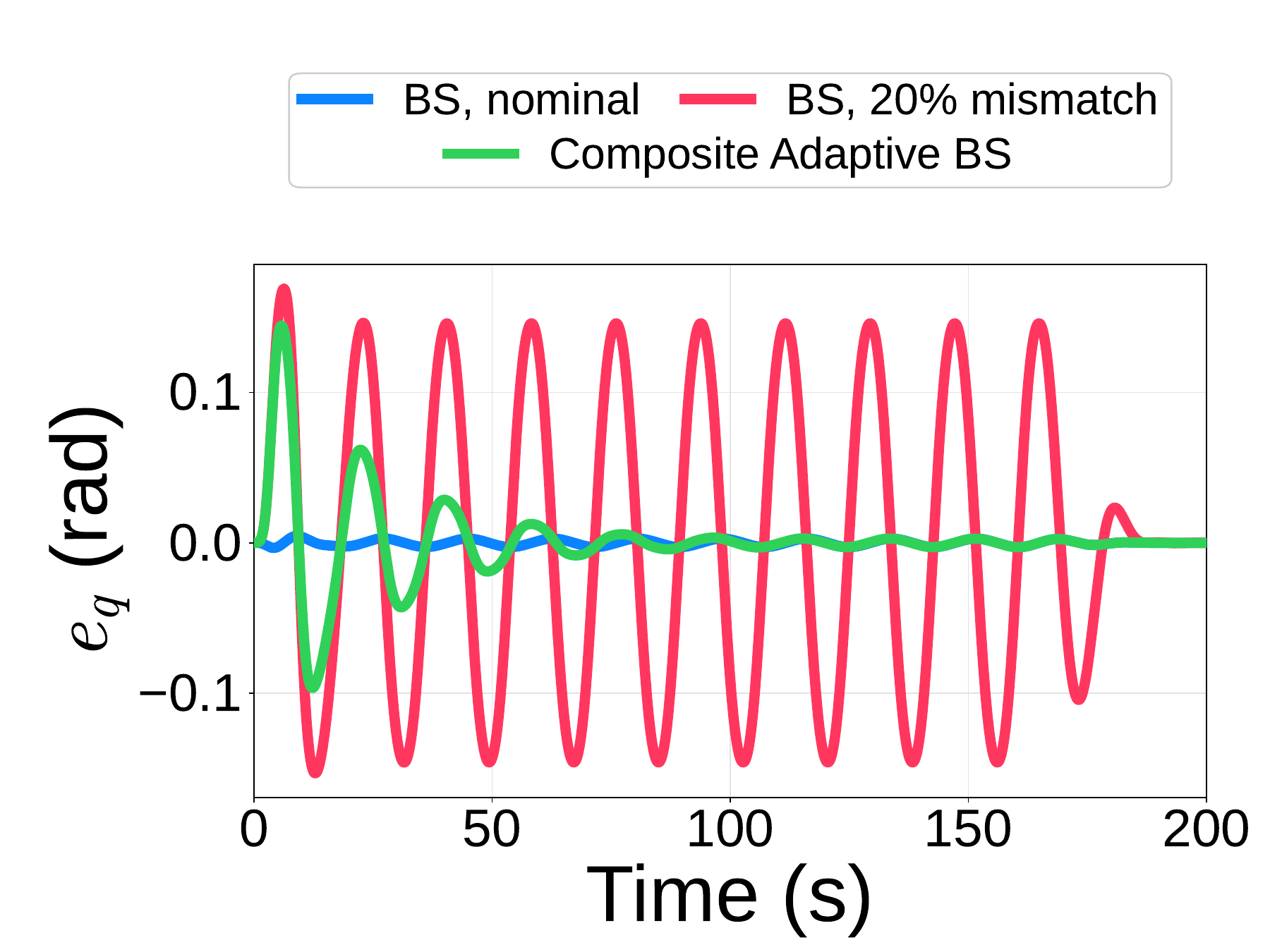}
        \caption{\ac{SEA} --- joint position error}
        \label{fig:SEA_q_error}
    \end{subfigure}
    \hfill
    \begin{subfigure}[b]{0.32\textwidth}
        \centering
        \includegraphics[width=\linewidth]{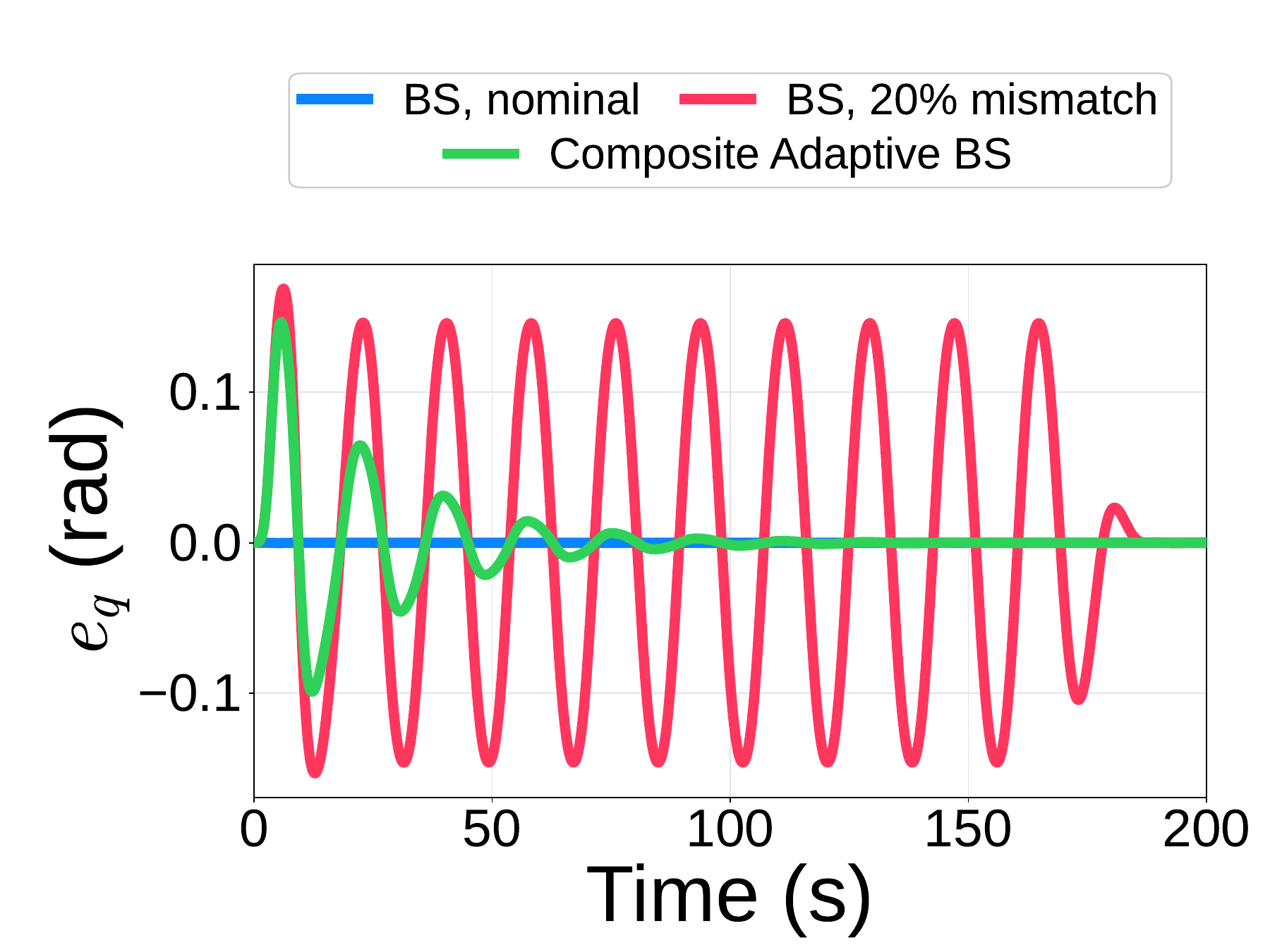}
        \caption{CompAct-VSA ---- joint position error}
        \label{fig:compact_q_error}
    \end{subfigure}
    \hfill
    \begin{subfigure}[b]{0.32\textwidth}
        \centering
        \includegraphics[width=\linewidth]{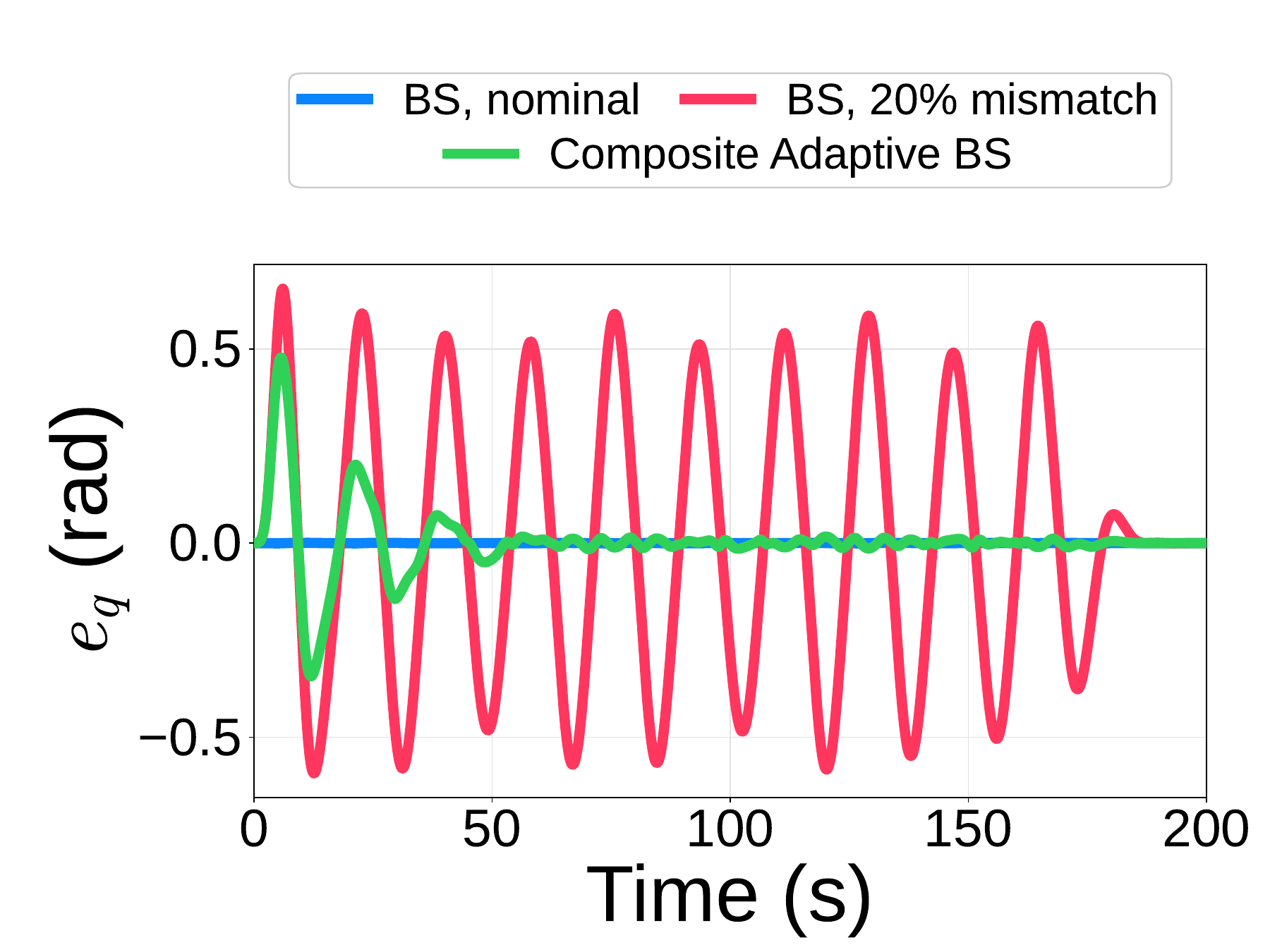}
        \caption{VSA-II --- joint position error}
        \label{fig:vsa2_q_error}
    \end{subfigure}

    \vspace{0.3cm}

    \begin{subfigure}[b]{0.32\textwidth}
        \centering
        \includegraphics[width=\linewidth]{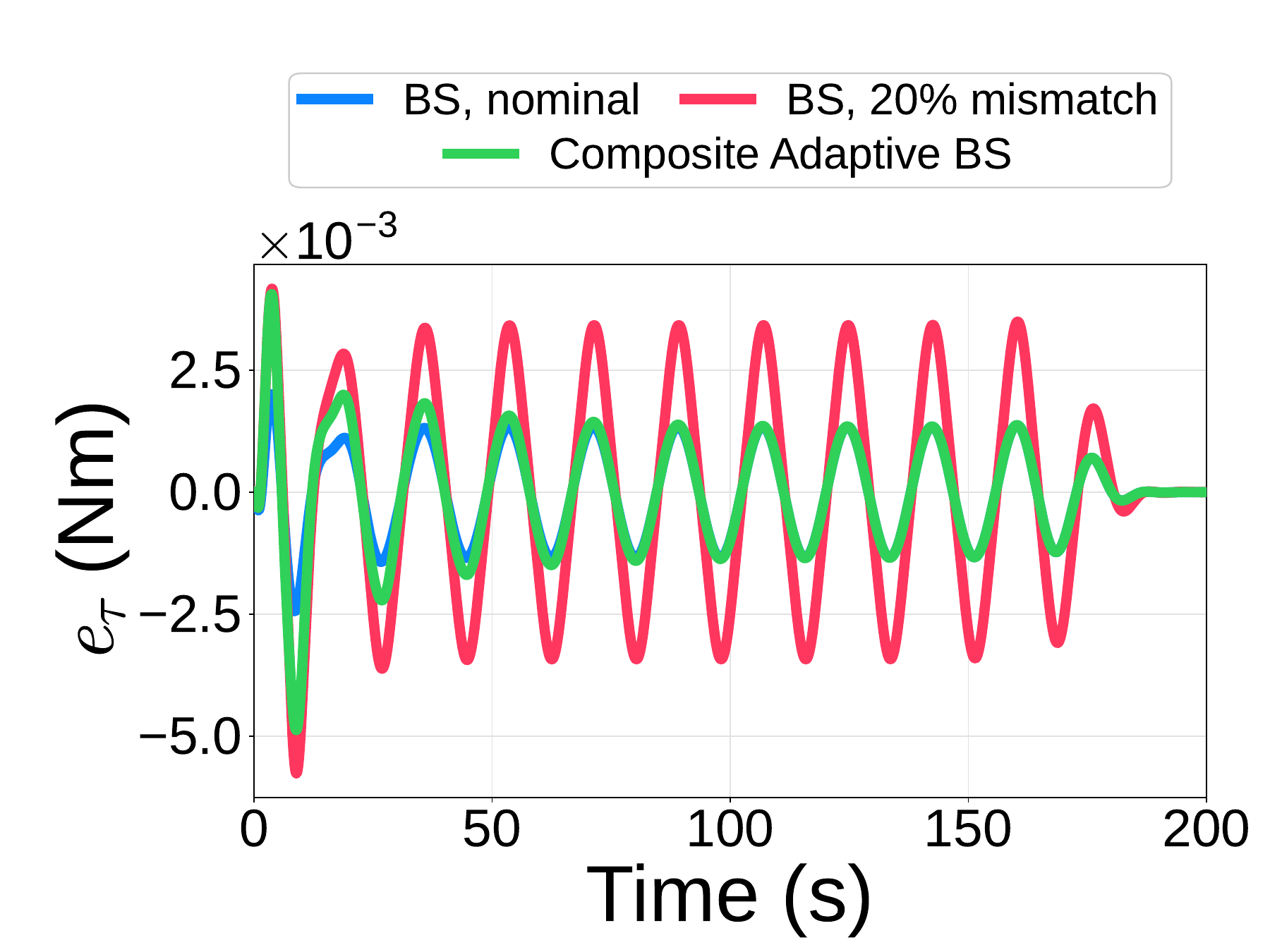}
        \caption{\ac{SEA} --- elastic torque error}
        \label{fig:SEA_tau_error}
    \end{subfigure}
    \hfill
    \begin{subfigure}[b]{0.32\textwidth}
        \centering
        \includegraphics[width=\linewidth]{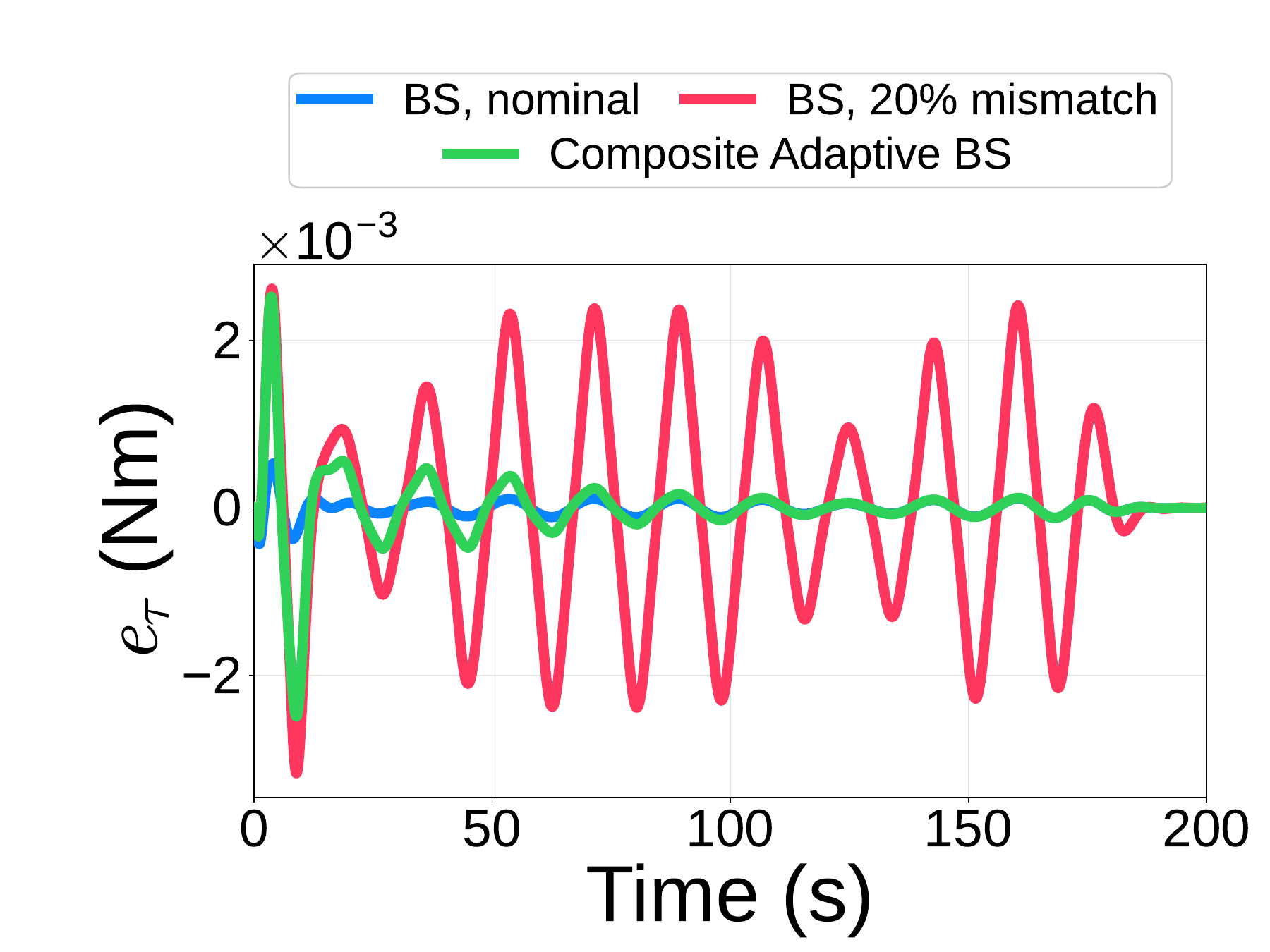}
        \caption{CompAct-VSA --- elastic torque error}
        \label{fig:compact_tau_error}
    \end{subfigure}
    \hfill
    \begin{subfigure}[b]{0.32\textwidth}
        \centering
        \includegraphics[width=\linewidth]{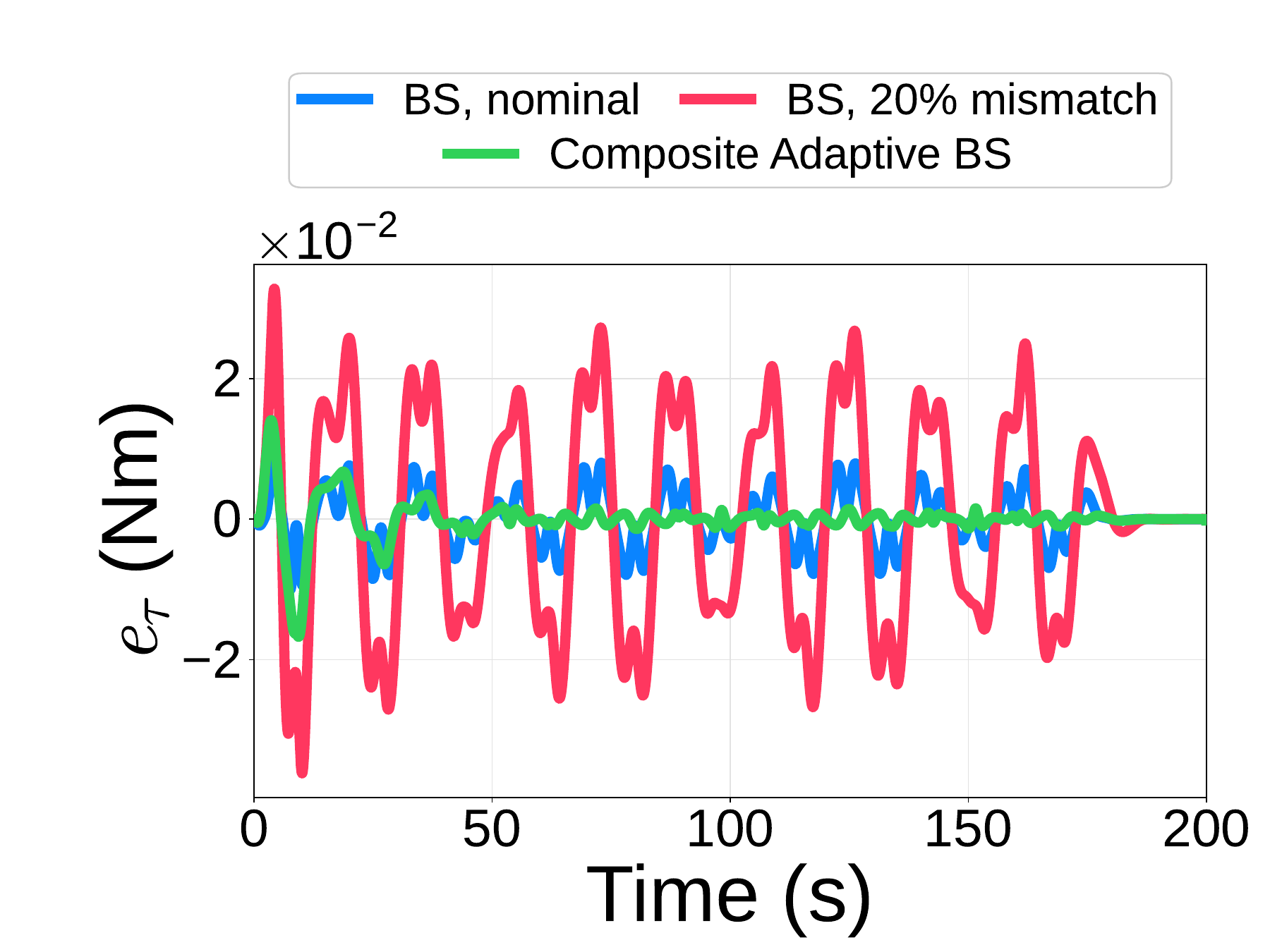}
        \caption{VSA-II --- elastic torque error}
        \label{fig:vsa2_tau_error}
    \end{subfigure}

    \caption{Tracking errors obtained for the three elastic actuator models: position error (top row) and elastic torque tracking error (bottom row), under nominal non-adaptive backstepping (blue), non-adaptive backstepping with $20\%$ parameter mismatch (red), and composite adaptive backstepping (green).}
    \label{fig:tracking_errors_all_models}
\end{figure*}

\subsection{Results and Discussion}
Figs.~\ref{fig:SEA_q_error},~\ref{fig:compact_q_error}, and~\ref{fig:vsa2_q_error} show the link-side position tracking errors for the \ac{SEA}, CompAct-VSA, and VSA-II, respectively, and the three backstepping controllers. The nominal non-adaptive backstepping controller, which has access to the true value of the elastic parameters, provides the nominal reference performance. When a $20\%$ parameter mismatch is introduced, the non-adaptive controller's performance degrades, with a residual error that propagates over the whole simulation in all cases. In contrast, when the proposed composite adaptive backstepping controller is initialised with the same $20\%$ mismatch, the position tracking error progressively reduces over time, with the tracking performance approaching the nominal case. 

The torque tracking errors depicted in Figs.~\ref{fig:SEA_tau_error},~\ref{fig:compact_tau_error}, and~\ref{fig:vsa2_tau_error} confirm the same behaviour observed for the three actuators, where the composite adaptive backstepping is able to reduce the tracking error over time, demonstrating that the adaptation mechanism effectively compensates for the elastic-model mismatch not only at the link level, but also in the realisation of the elastic torque required by the backstepping law. 
Graphical results are confirmed by numerical data reported in Table~\ref{tab:numerical_performance}, both in terms of \ac{RMSE} and maximum absolute error of position, velocity, and torque tracking. This confirms that the proposed adaptation mechanism is able to recover the tracking performance without requiring the nominal elastic parameters to be precisely known a priori.
It should be noted that the lower \ac{RMSE} and maximum absolute error values reported for the composite adaptive controller over the final $30\%$ of the simulation, i.e., from $t = 140\,\mathrm{s}$, compared with those reported for the nominal non-adaptive backstepping case, should not be interpreted as a direct indication of better performance than the nominal controller. The two values are computed over different time intervals: the adaptive results refer only to the interval $t\in[140,200]\,\mathrm{s}$, whereas the nominal results are computed over the entire simulation. Since the considered reference trajectory returns the link position to zero toward the end of the simulation, the tracking error becomes smaller.
Additionally, the Table shows that the large error values are mostly concentrated in the initial adaptation transient, with peak values in the position tracking values of $1.44 \times 10^{-1} \,\mathrm{rad}$ and $1.46 \times 10^{-1}\,\mathrm{rad}$ for the \ac{SEA} and CompAct-VSA cases, respectively, and reaching $4.78 \times 10^{-1}\,\mathrm{rad}$ for the VSA-II. However, the larger VSA-II peak can be partially attributed to the finite-order polynomial approximation of the elastic torque, which is introduced since an exact linear parameter representation is not available with the chosen elastic parameters. As a result, the composite adaptive controller must simultaneously compensate for both the initial parameter mismatch and the truncation residual, i.e., $\varepsilon$ in \eqref{eq:linear_param_with_error}, leading to an initially higher error. 

\begin{figure*}[htbp]
    \centering

    \begin{subfigure}[b]{0.32\textwidth}
        \centering
        \includegraphics[width=\linewidth]{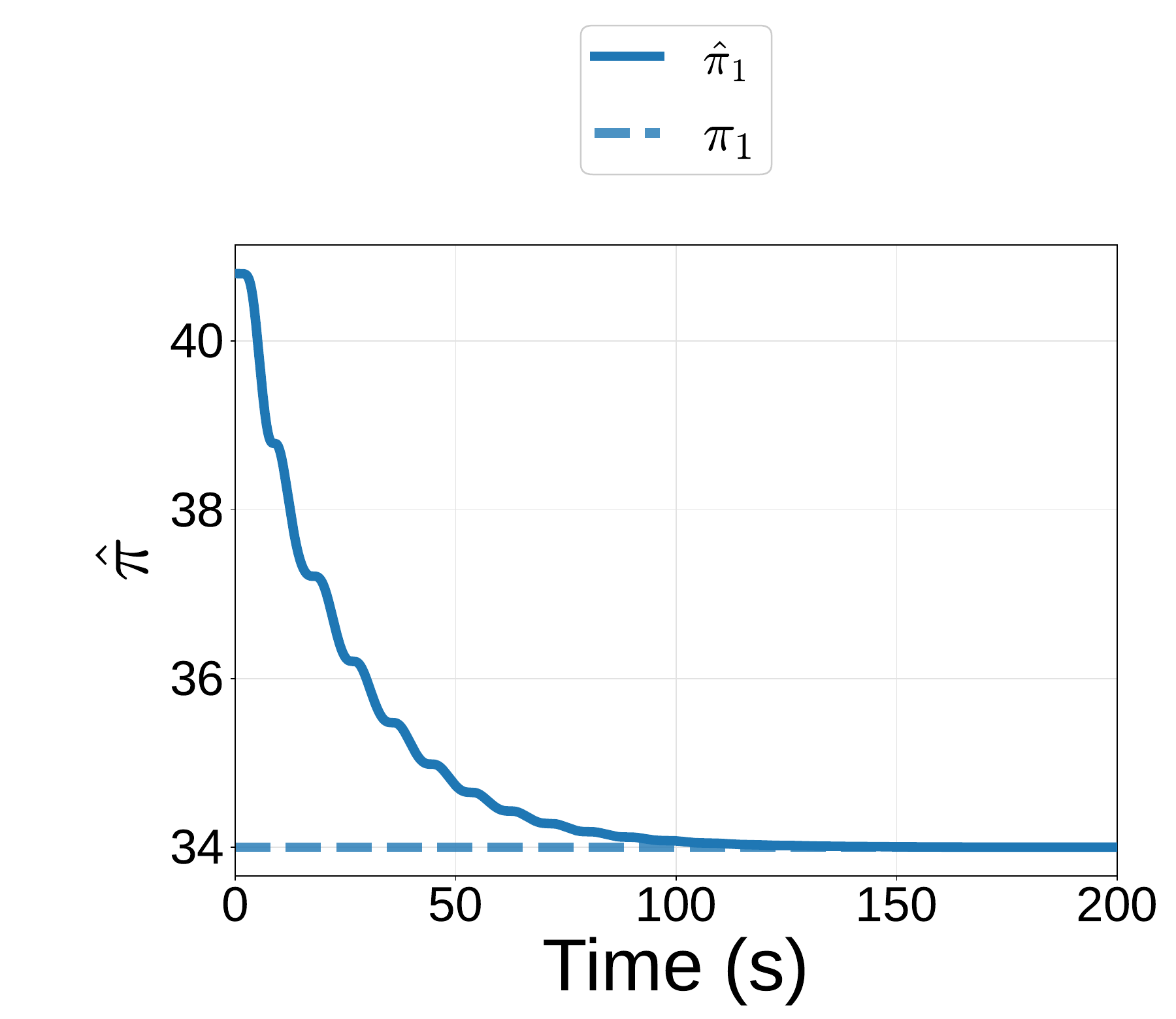}
        \caption{\ac{SEA}}
        \label{fig:SEA_parameters}
    \end{subfigure}
    \hfill
    \begin{subfigure}[b]{0.32\textwidth}
        \centering
        \includegraphics[width=\linewidth]{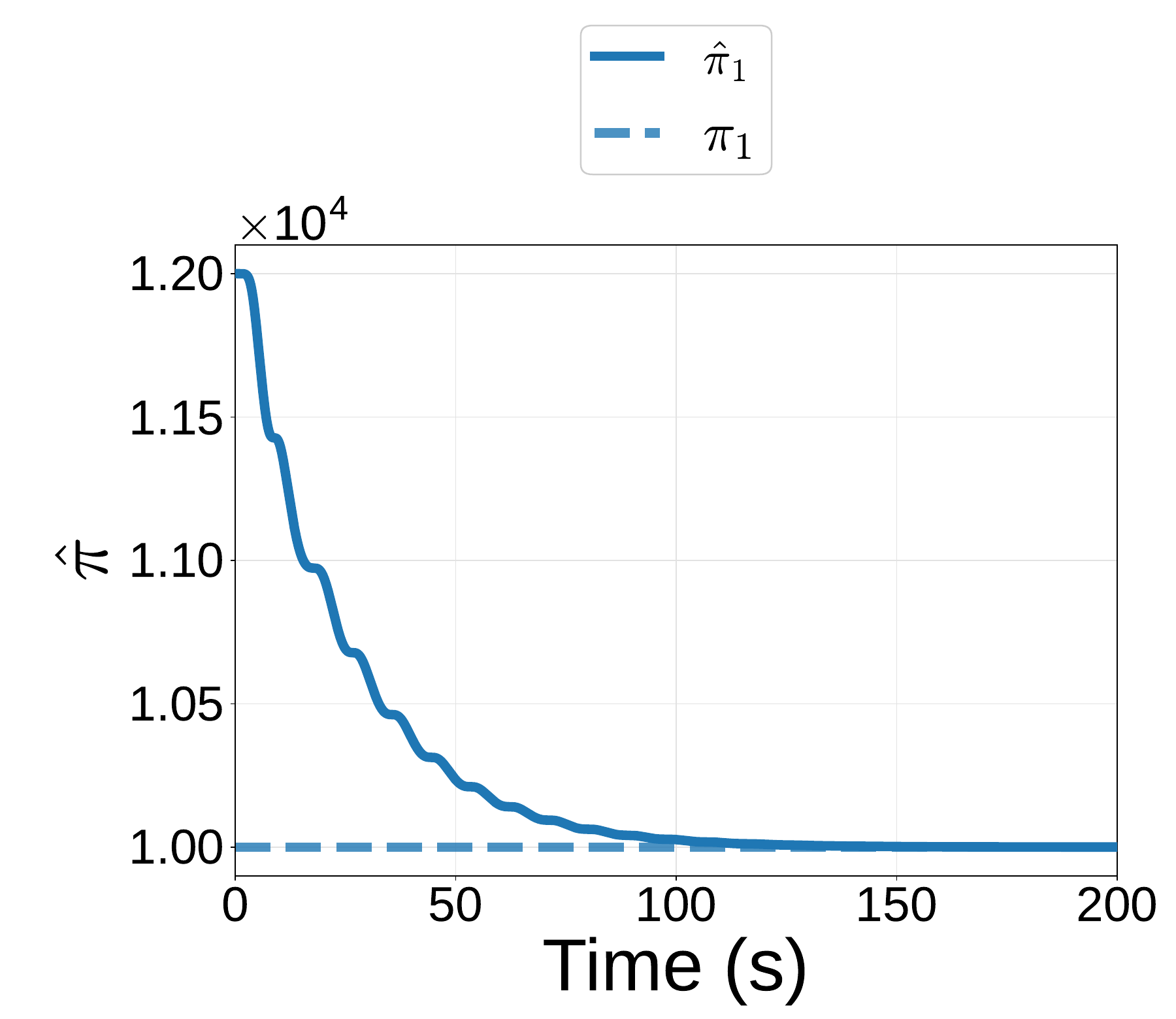}
        \caption{CompAct-VSA}
        \label{fig:compact_parameters}
    \end{subfigure}
    \hfill
    \begin{subfigure}[b]{0.32\textwidth}
        \centering
        \includegraphics[width=\linewidth]{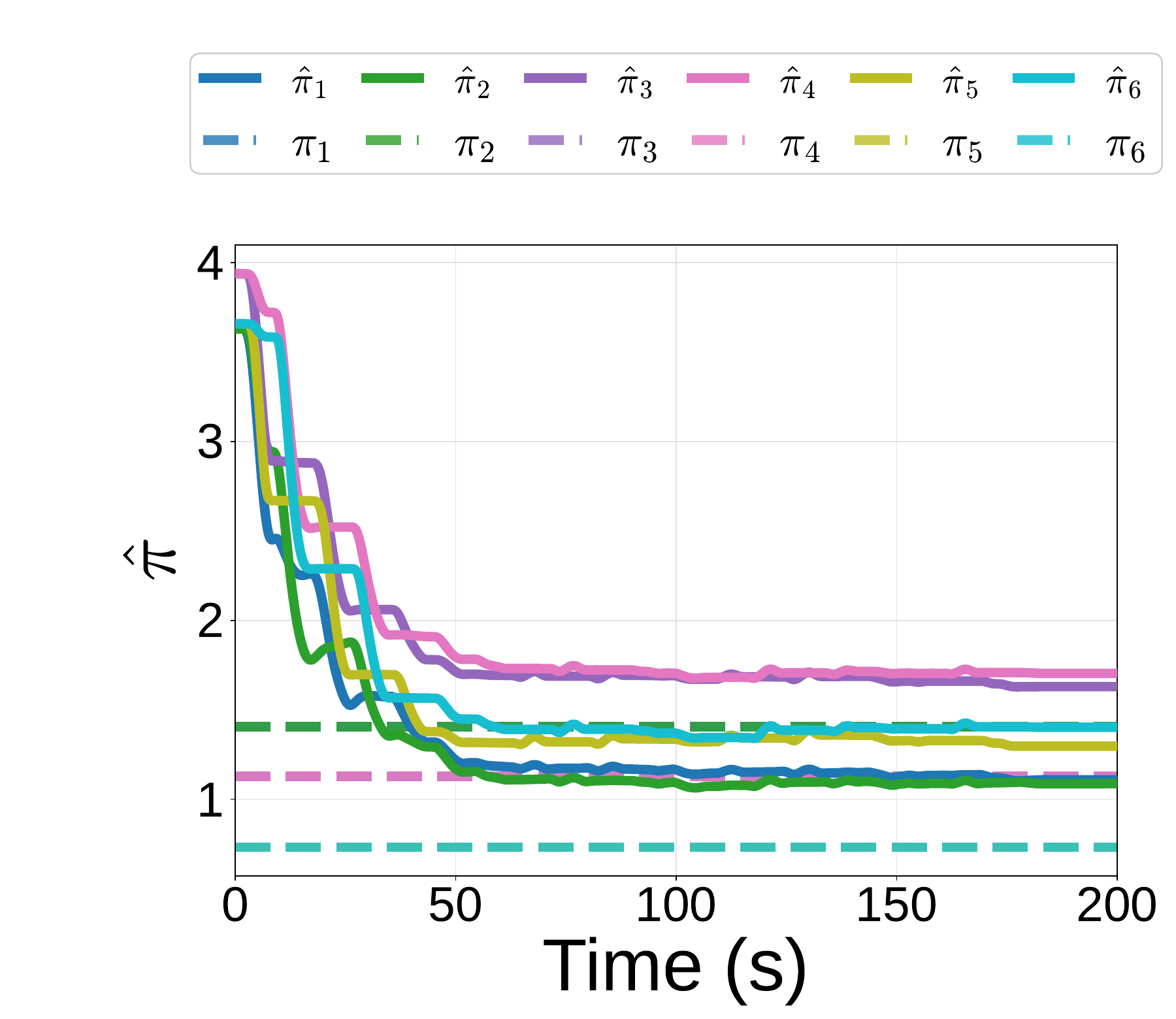}
        \caption{VSA-II}
        \label{fig:vsa2_parameters}
    \end{subfigure}

    \caption{Evolution of the estimated elastic parameters for the three actuator models under the composite adaptive backstepping controller. Solid lines denote the estimated coefficients, while dashed lines indicate the corresponding nominal values.}
    \label{fig:parameters_all_models}
\end{figure*}

\begin{figure}[htbp!]
    \centering
    \includegraphics[width=0.9\columnwidth]{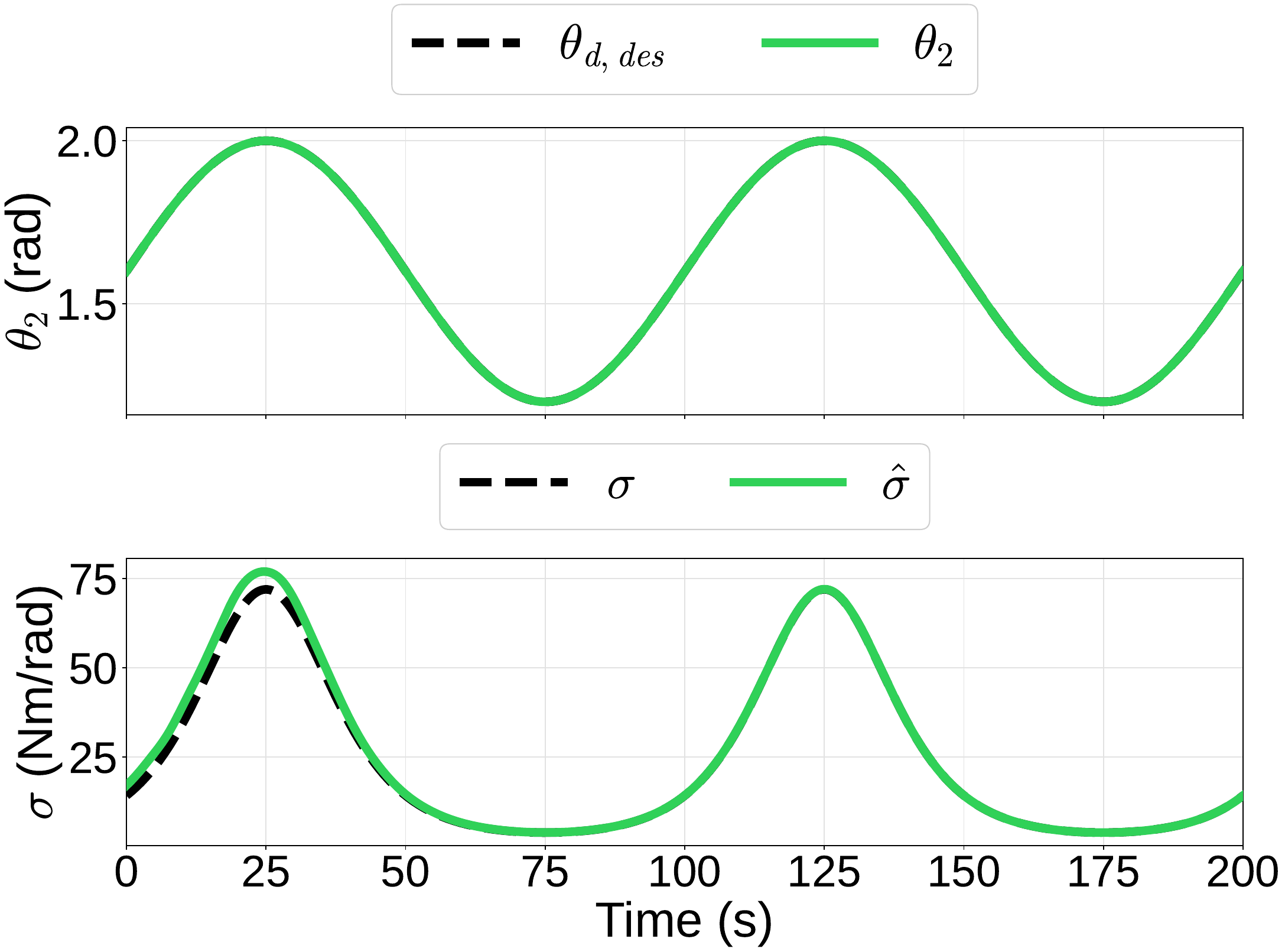}
    \caption{Variation of the stiffness-adjuster motor position $\theta_2$ (top) and corresponding elastic stiffness $\sigma(\theta_2)$ (bottom) for the CompAct-VSA. The continuously varying $\theta_2$ produces a time-varying elastic stiffness throughout the motion. Although an initial $20\%$ parameter mismatch, the estimated stiffness $\hat{\sigma}$ progressively converges to its nominal value $\sigma$.}
    \label{fig:compact_stiffness}
\end{figure}

The evolution of the estimated elastic parameters $\hat{\pi}$ is reported in Fig.~\ref{fig:parameters_all_models}. For the \ac{SEA}, shown in Fig.~\ref{fig:SEA_parameters}, the estimate of the selected elastic parameter progressively decreases from the incorrect initial value to the nominal one. Since the elastic torque model is linear with its parameter, convergence of the parameter directly translates into convergence of the elastic torque model. This behaviour therefore provides a direct indication that the adaptive law also successfully identifies the unknown parameter for the considered trajectory. 
Also for the CompAct-VSA, the elastic torque remains linear with respect to the chosen estimated elastic parameter, and the parameter progressively approaches its nominal value, as shown in Fig.~\ref{fig:compact_parameters}. Since a distinctive feature of this class of systems is the possibility to vary the elastic stiffness during the motion, Figure~\ref{fig:compact_stiffness} reports the evolution over time of the second motor position $\theta_2$ together with the corresponding elastic stiffness $\sigma(\theta_2)$. This allows evaluation of the controller not only under fixed operating conditions but also while the elastic characteristic varies continuously over a wide range. 

As shown, starting from the imposed mismatch, the estimated stiffness $\hat{\sigma}(\theta_2(t))$ progressively approaches the actual stiffness $\sigma(\theta_2(t))$ since the estimated unknown parameter approaches its nominal value. 
It is worth noting that the observed parameter convergence in the \ac{SEA} and CompAct-VSA cases should be interpreted as an empirical observation for the considered trajectories and operating conditions, and not as a general guarantee of parameter convergence. For adaptive parameter convergence, the demonstration of a persistent excitation condition is required. However, the use of the composite term in the adaptive law of \eqref{eq:adaptation_law_ABS} provides additional information compared with a standard direct adaptive law, promoting the adjustment of the parameter estimate while recovering the tracking performance.
For the VSA-II model, the elastic stiffness is continuously varied as in the previous case. Fig.~\ref{fig:vsa2_parameters} reports the evolution over time of the $\pi$ coefficients of the composite adaptive backstepping approach together with their corresponding nominal values. A polynomial order of $N=6$ is adopted, resulting in $6$ coefficients. In this case, the estimated parameters do not converge to constant values and vary throughout the simulation. However, this behaviour is expected and should not be interpreted as a failure of the composite adaptive controller. Yet, the small oscillations observed during the steady-state phase can be attributed to the continuous compensation of the residual model error introduced by the finite-order polynomial approximation. Therefore, the results show that accurate tracking is recovered despite the absence of parameter convergence, highlighting the distinction between parameter convergence and tracking convergence.


\begin{table*}[htbp]
    \centering
    \small   
    \setlength{\cmidrulewidth}{0.2pt}
    \setlength{\tabcolsep}{2pt}
    \renewcommand{\arraystretch}{1.25}
    \caption{Numerical tracking performance for the three actuator models under third- and fourth-order backstepping (System Relative Degree $r$). For each order, nominal non-adaptive backstepping, non-adaptive backstepping with $20\%$ parameter mismatch, and composite adaptive backstepping initialized with the same $20\%$ mismatch are considered. For the composite adaptive controller, both the complete simulation (full) and the steady-state interval $t\in[140,200]\,\mathrm{s}$ (final) are reported.}
    \label{tab:numerical_performance}
    \begin{tabular*}{\textwidth}{@{\extracolsep{\fill}} llccccccc}
        \toprule
        \multicolumn{2}{c}{\textbf{Controller}} &
        \textbf{System Relative} &
        \multicolumn{2}{c}{\textbf{Position Error}} &
        \multicolumn{2}{c}{\textbf{Velocity Error}} &
        \multicolumn{2}{c}{\textbf{Torque Error}} \\
        &
        &
        \textbf{Degree ($r$)} &
        \textbf{RMSE (rad)} &
        \textbf{Max (rad)} &
        \textbf{RMSE (rad/s)} &
        \textbf{Max (rad/s)} &
        \textbf{RMSE (Nm)} &
        \textbf{Max (Nm)} \\
        \midrule

        \rowcolor{seaHead}
        \multicolumn{9}{c}{\textbf{SEA}} \\
        \midrule

        \rowcolor{seaLight}
        & BS, nominal
        & 3
        & $1.89 \times 10^{-3}$ & $4.66 \times 10^{-3}$
        & $7.26 \times 10^{-4}$ & $2.54 \times 10^{-3}$
        & $9.14 \times 10^{-4}$ & $2.44 \times 10^{-3}$
        \\

        \rowcolor{seaLight}
        & BS, $20\%$ mismatch
        & 3
        & $9.89 \times 10^{-2}$ & $1.69 \times 10^{-1}$
        & $3.57 \times 10^{-2}$ & $9.29 \times 10^{-2}$
        & $2.21 \times 10^{-3}$ & $5.76 \times 10^{-3}$
        \\

        \rowcolor{seaLight}
        & Composite Adaptive BS, full
        & 3
        & $2.74 \times 10^{-2}$ & $1.44 \times 10^{-1}$
        & $1.10 \times 10^{-2}$ & $6.85 \times 10^{-2}$
        & $1.19 \times 10^{-3}$ & $4.88 \times 10^{-3}$
        \\

        \rowcolor{seaLight}
        & Composite Adaptive BS, final
        & 3
        & $1.51 \times 10^{-3}$ & $2.87 \times 10^{-3}$
        & $5.27 \times 10^{-4}$ & $1.01 \times 10^{-3}$
        & $7.21 \times 10^{-4}$ & $1.37 \times 10^{-3}$
        \\
        \cmidrule(lr){2-9}

        \rowcolor{seaLight}
        & BS, nominal
        & 4
        & $4.30 \times 10^{-5}$ & $8.81 \times 10^{-5}$
        & $1.83 \times 10^{-5}$ & $8.05 \times 10^{-5}$
        & $2.18 \times 10^{-4}$ & $4.64 \times 10^{-4}$
        \\

        \rowcolor{seaLight}
        & BS, $20\%$ mismatch
        & 4
        & $9.88 \times 10^{-2}$ & $1.69 \times 10^{-1}$
        & $3.56 \times 10^{-2}$ & $9.26 \times 10^{-2}$
        & $8.67 \times 10^{-4}$ & $2.35 \times 10^{-3}$
        \\

        \rowcolor{seaLight}
        & Composite Adaptive BS, full
        & 4
        & $2.74 \times 10^{-2}$ & $1.46 \times 10^{-1}$
        & $1.10 \times 10^{-2}$ & $6.83 \times 10^{-2}$
        & $3.14 \times 10^{-4}$ & $1.66 \times 10^{-3}$
        \\

        \rowcolor{seaLight}
        & Composite Adaptive BS, final
        & 4
        & $8.22 \times 10^{-5}$ & $2.12 \times 10^{-4}$
        & $3.48 \times 10^{-5}$ & $1.05 \times 10^{-4}$
        & $1.76 \times 10^{-4}$ & $3.84 \times 10^{-4}$
        \\

        \midrule

        \rowcolor{compHead}
        \multicolumn{9}{c}{\textbf{CompAct-VSA}} \\
        \midrule

        \rowcolor{compLight}
        & BS, nominal
        & 3
        & $2.05 \times 10^{-3}$ & $6.18 \times 10^{-3}$
        & $8.01 \times 10^{-4}$ & $2.32 \times 10^{-3}$
        & $9.68 \times 10^{-4}$ & $2.84 \times 10^{-3}$
        \\

        \rowcolor{compLight}
        & BS, $20\%$ mismatch
        & 3
        & $9.89 \times 10^{-2}$ & $1.69 \times 10^{-1}$
        & $3.57 \times 10^{-2}$ & $9.26 \times 10^{-2}$
        & $2.18 \times 10^{-3}$ & $5.72 \times 10^{-3}$
        \\

        \rowcolor{compLight}
        & Composite Adaptive BS, full
        & 3
        & $2.79 \times 10^{-2}$ & $1.45 \times 10^{-1}$
        & $1.11 \times 10^{-2}$ & $6.91 \times 10^{-2}$
        & $1.25 \times 10^{-3}$ & $4.87 \times 10^{-3}$
        \\

        \rowcolor{compLight}
        & Composite Adaptive BS, final
        & 3
        & $8.34 \times 10^{-4}$ & $2.68 \times 10^{-3}$
        & $2.85 \times 10^{-4}$ & $7.75 \times 10^{-4}$
        & $4.08 \times 10^{-4}$ & $1.25 \times 10^{-3}$
        \\
        \cmidrule(lr){2-9}

        \rowcolor{compLight}
        & BS, nominal
        & 4
        & $3.12 \times 10^{-5}$ & $1.44 \times 10^{-4}$
        & $5.52 \times 10^{-5}$ & $2.30 \times 10^{-4}$
        & $9.55 \times 10^{-5}$ & $5.32 \times 10^{-4}$
        \\

        \rowcolor{compLight}
        & BS, $20\%$ mismatch
        & 4
        & $9.88 \times 10^{-2}$ & $1.69 \times 10^{-1}$
        & $3.56 \times 10^{-2}$ & $9.26 \times 10^{-2}$
        & $1.25 \times 10^{-3}$ & $3.17 \times 10^{-3}$
        \\

        \rowcolor{compLight}
        & Composite Adaptive BS, full
        & 4
        & $2.79 \times 10^{-2}$ & $1.46 \times 10^{-1}$
        & $1.12 \times 10^{-2}$ & $6.92 \times 10^{-2}$
        & $4.19 \times 10^{-4}$ & $2.52 \times 10^{-3}$
        \\

        \rowcolor{compLight}
        & Composite Adaptive BS, final
        & 4
        & $8.33 \times 10^{-5}$ & $2.59 \times 10^{-4}$
        & $5.09 \times 10^{-5}$ & $1.30 \times 10^{-4}$
        & $6.34 \times 10^{-5}$ & $1.19 \times 10^{-4}$
        \\

        \midrule

        \rowcolor{vsaHead}
        \multicolumn{9}{c}{\textbf{VSA-II}} \\
        \midrule

        \rowcolor{vsaLight}
        & BS, nominal
        & 3
        & $8.02 \times 10^{-4}$ & $1.76 \times 10^{-3}$
        & $4.57 \times 10^{-4}$ & $1.59 \times 10^{-3}$
        & $5.40 \times 10^{-3}$ & $1.39 \times 10^{-2}$
        \\

        \rowcolor{vsaLight}
        & BS, $20\%$ mismatch
        & 3
        & $3.51 \times 10^{-1}$ & $6.55 \times 10^{-1}$
        & $1.27 \times 10^{-1}$ & $2.72 \times 10^{-1}$
        & $1.76 \times 10^{-2}$ & $4.19 \times 10^{-2}$
        \\

        \rowcolor{vsaLight}
        & Composite Adaptive BS, full
        & 3
        & $8.70 \times 10^{-2}$ & $4.77 \times 10^{-1}$
        & $3.68 \times 10^{-2}$ & $2.13 \times 10^{-1}$
        & $3.77 \times 10^{-3}$ & $1.91 \times 10^{-2}$
        \\

        \rowcolor{vsaLight}
        & Composite Adaptive BS, final
        & 3
        & $5.03 \times 10^{-3}$ & $1.20 \times 10^{-2}$
        & $5.18 \times 10^{-3}$ & $2.24 \times 10^{-2}$
        & $1.31 \times 10^{-3}$ & $2.85 \times 10^{-3}$
        \\
        \cmidrule(lr){2-9}

        \rowcolor{vsaLight}
        & BS, nominal
        & 4
        & $3.66 \times 10^{-4}$ & $8.49 \times 10^{-4}$
        & $2.66 \times 10^{-4}$ & $8.42 \times 10^{-4}$
        & $3.89 \times 10^{-3}$ & $1.00 \times 10^{-2}$
        \\

        \rowcolor{vsaLight}
        & BS, $20\%$ mismatch
        & 4
        & $3.51 \times 10^{-1}$ & $6.55 \times 10^{-1}$
        & $1.27 \times 10^{-1}$ & $2.72 \times 10^{-1}$
        & $1.51 \times 10^{-2}$ & $3.62 \times 10^{-2}$
        \\

        \rowcolor{vsaLight}
        & Composite Adaptive BS, full
        & 4
        & $8.70 \times 10^{-2}$ & $4.78 \times 10^{-1}$
        & $3.68 \times 10^{-2}$ & $2.13 \times 10^{-1}$
        & $2.85 \times 10^{-3}$ & $1.67 \times 10^{-2}$
        \\

        \rowcolor{vsaLight}
        & Composite Adaptive BS, final
        & 4
        & $5.00 \times 10^{-3}$ & $1.16 \times 10^{-2}$
        & $5.17 \times 10^{-3}$ & $2.24 \times 10^{-2}$
        & $4.31 \times 10^{-4}$ & $1.55 \times 10^{-3}$
        \\

        \bottomrule
    \end{tabular*}
\end{table*}

%

\section{Experimental Validation} \label{sec:exp}

\begin{figure}[htbp]
\centering
\begin{minipage}{0.25\textwidth}
    \centering
    \includegraphics[width=\textwidth]{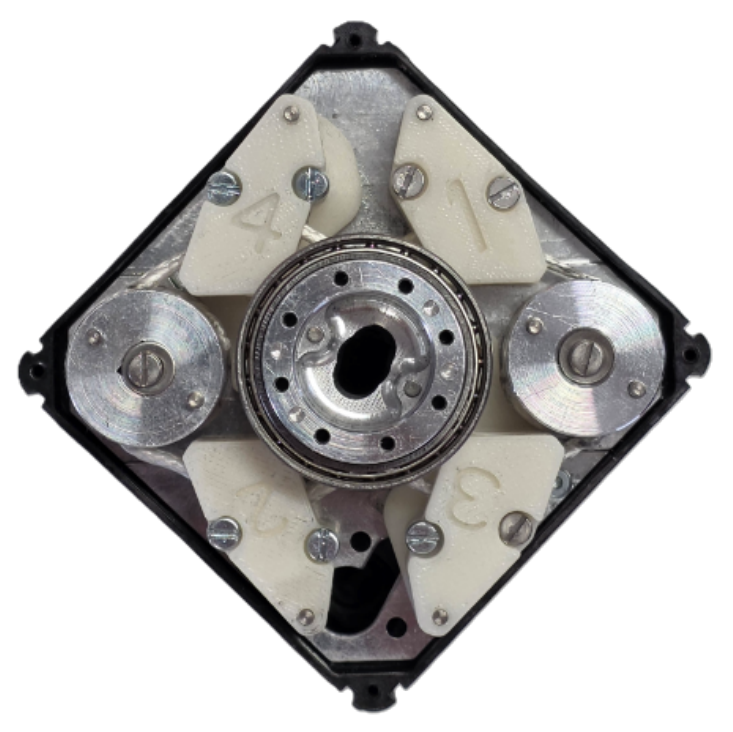}
    \par\vspace{0.1cm} 
    (a)
\end{minipage}
\hfill 
\begin{minipage}{0.15\textwidth}
    \centering
    \includegraphics[width=\textwidth]{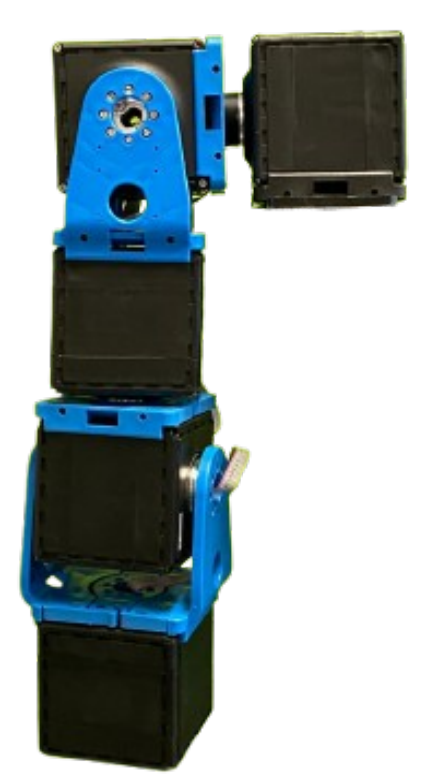}
    \par\vspace{0.1cm} 
    (b)
\end{minipage}
\caption{(a) Detail of the VSA Cube actuator \cite{catalano2011vsa} section, and (b) a robotic arm composed of 5 VSA Cubes.}
\label{fig:vsaCube}
\end{figure}

The experimental validation is performed with an arm composed of $5$ VSA Cubes \cite{catalano2011vsa}, a class of \ac{A-A  VSAs}, presented in Fig.~\ref{fig:vsaCube}.

\subsection{VSA Cube Model}
 In the VSA Cube, the positions of the two motors simultaneously determine the link equilibrium and the joint stiffness, and the elastic torque results from the sum of the contributions generated by the agonistic-antagonistic mechanisms, i.e., $ \tau_{\textnormal{el}} = \tau_{\textnormal{el},1}(\phi_1) + \tau_{\textnormal{el},2}(\phi_2)$.
 In \cite{catalano2011vsa, della2017quest}, the authors identify the parametric function that best fits the experimental torque-deflection data of the VSA Cube actuator. 
It is equal to
\begin{equation}
 \tau_{\textnormal{el}}= k_1 \sinh\big(a_1(q-\theta_1 + c_1)\big) + k_2 \sinh\big(a_2(q-\theta_2 + c_2)\big) \, .
 \label{eq:elastic_torque_fun}
\end{equation}
Defining the elastic deflection of the $i$-th spring as $\phi_i = q - \theta_i$, the stiffness contribution of the $i$-th spring is obtained as the partial derivative of the elastic torque with respect to $\phi_i$, which leads to
\begin{equation}
    \sigma_i(\phi_i) = k_i a_i \cosh\big(a_i (\phi_i + c_i)\big),  \qquad   i = \{1, 2\}.
\end{equation}
Physically,
\begin{itemize}
    \item $a_i$: is the shape factor. This parameter is expressed in \textnormal{rad}$^{-1}$ and defines the rate of non-linearity of the elastic response.
    \item $k_i$: is the torque scaling factor. This parameter is expressed in \textnormal{Nm}, and it depends on the linear stiffness of the physical spring mounted in the actuator.
    \item $c_i$: is the deflection offset. This parameter is expressed in \textnormal{rad} and accounts for the shift of the rest position of the $i$-th spring.
    \item For small values of the shifted deflection, i.e., $\phi_i + c_i \approx 0$ $\forall i$, the $i$-th spring behaves linearly with stiffness $k_i a_i$. In the rest configuration $\phi_i = 0$, the joint stiffness is instead given by $\sum_{i = 1}^{2} k_i a_i \cosh(a_i c_i)$, which reduces to $\sum_{i = 1}^{2} k_i a_i$ only for $c_i = 0$.
\end{itemize}
The datasheet values \cite{catalano2011vsa} for these parameters are  $k_1=k_2=0.02$ $\textnormal{Nm}$, $a_1=a_2=11$  $\textnormal{rad}^{-1}$, and $c_1=c_2=0$  $\textnormal{rad}$, assuming symmetric behavior of the two motors. 

This actuator is velocity-controllable; there is no force/torque sensor, and its nominal elastic model is not in the parameter-linear form.

\subsection{System Definition}

To highlight our manipulable input, we adopt a change of coordinates by introducing two new variables, $\theta_\textnormal{s}$ and $\theta_\textnormal{d}$. These represent the effective knobs to separately control the link equilibrium and the internal deflection, regulating the stiffness, respectively
\begin{equation}
    \begin{cases}
        \theta_{\textnormal{s}} = \dfrac{\theta_1 + \theta_2}{2} \\
        \theta_{\textnormal{d}} = \dfrac{\theta_1 - \theta_2}{2} \, .
    \end{cases}
    \label{eq:theta_s theta_d}
\end{equation}

Consequently, we set $u = \dot{\theta}_\textnormal{s}$ as the manipulable input, whereas $\theta_\textnormal{d}$ is treated as an external, non-manipulable input directly considered in the drift vector field $h(x_1, x_2)$ of the $x_2$ dynamics.
The time derivative of the elastic torque dictates the $x_2$ dynamics. By substituting the motor positions with $\theta_1 = \theta_{\textnormal{s}} + \theta_{\textnormal{d}}$ and $\theta_2 = \theta_{\textnormal{s}} - \theta_{\textnormal{d}}$, the spring deflections become $\phi_1 = q - \theta_{\textnormal{s}} - \theta_{\textnormal{d}}$ and $\phi_2 = q - \theta_{\textnormal{s}} + \theta_{\textnormal{d}}$, and the formulation directly becomes
\begin{equation}
    \begin{split}
        \dot{x}_2 = \dot{\tau}_{\textnormal{el}} &= k_1 a_1 \cosh\big(a_1(q-\theta_{\textnormal{s}}-\theta_{\textnormal{d}}+c_1)\big)(\dot{q}-\dot{\theta}_{\textnormal{s}}-\dot{\theta}_{\textnormal{d}}) \\
        &\quad + k_2 a_2 \cosh\big(a_2(q-\theta_{\textnormal{s}}+\theta_{\textnormal{d}}+c_2)\big)(\dot{q}-\dot{\theta}_{\textnormal{s}}+\dot{\theta}_{\textnormal{d}}) \\
        &= \sigma_1(\phi_1)(\dot{q}-\dot{\theta}_{\textnormal{s}}-\dot{\theta}_{\textnormal{d}}) + \sigma_2(\phi_2)(\dot{q}-\dot{\theta}_{\textnormal{s}}+\dot{\theta}_{\textnormal{d}}) \, .
    \end{split}
    \label{eq:tau_el_dyn_th1_and_th2}
\end{equation}

For a standard backstepping controller with known actuator parameters, the state vectors are defined as $x_1 = \begin{bmatrix} e & \dot{e} \end{bmatrix}^T$ and ${x}_2 = {\tau}_{\textnormal{el}}$. Since $f(x_1)$ and $g(x_1)$ in Eq.~\eqref{eq:backstepping_dyn} do not depend on the actuator parameters, we directly derive the exact functions $h(x_1, x_2)$ and $l(x_1, x_2)$ from the hyperbolic formulation\footnote{With a slight abuse of notation, $h$ and $l$ also depend on the motor positions and on $\dot{\theta}_{\textnormal{d}}$.}
\begin{equation}
        h(x_1, x_2) = \sigma_1(\phi_1)(\dot{q}-\dot{\theta}_{\textnormal{d}}) + \sigma_2(\phi_2)(\dot{q}+\dot{\theta}_{\textnormal{d}}) \, ,
    \label{eq:h_function_exact}
\end{equation}
\begin{equation}
        l(x_1, x_2) = - \big(\sigma_1(\phi_1) + \sigma_2(\phi_2)\big) \, .
    \label{eq:l_function_exact}
\end{equation}
Notably, $l(x_1, x_2)$ corresponds to the opposite of the overall joint stiffness.

However, to design the adaptive control, we require the elastic torque to be expressed as a linear combination of the unknown parameters \cite{slotine1991applied}. This assumption is not valid for the nominal hyperbolic formulation, since the parameters $a_i$ and $c_i$ appear inside the nonlinear functions.

Therefore, we perform a fifth-order polynomial expansion of the elastic torque around $\phi_1=\phi_2=0$. Due to the offsets $c_i$, both odd- and even-order terms appear, yielding
\begin{equation}
    \tau_{\textnormal{el}} = \pi_0 + \sum_{i=1}^{2} Y_i(\phi_i)\, \pi_i + \varepsilon ,
    \label{eq:taylor_tau_i}
\end{equation}
where $\varepsilon = O\big(\|(\phi_1,\phi_2)\|^{6}\big)$ is the truncation residual, $Y_i = \begin{bmatrix} \phi_i & \phi_i^2 & \phi_i^3 & \phi_i^4 & \phi_i^5 \end{bmatrix}$, and, defining $C_i = \cosh(a_i c_i)$ and $S_i = \sinh(a_i c_i)$,
\begin{equation}
    \pi_i =
    \begin{bmatrix}
        k_i a_i\, C_i \\[2pt]
        \tfrac{1}{2!}\, k_i a_i^2\, S_i \\[2pt]
        \tfrac{1}{3!}\, k_i a_i^3\, C_i \\[2pt]
        \tfrac{1}{4!}\, k_i a_i^4\, S_i \\[2pt]
        \tfrac{1}{5!}\, k_i a_i^5\, C_i
    \end{bmatrix}, \qquad i = \{1,2\}.
    \label{eq:pi_i}
\end{equation}
The term $\pi_0 = k_1 S_1 + k_2 S_2$ collects the constant contributions of both springs, which cannot be identified separately. This isolates the linear and non-linear contributions and allows us to express $\tau_{\textnormal{el}}$ as a linear function of the parameter vector $\pi = [\pi_0 \;\, \pi_1^T \;\, \pi_2^T]^T \in \mathbb{R}^{11}$, whose real value is assumed unknown but slowly varying ($\dot{\pi} \cong 0$). Accordingly, the estimated elastic torque is $\hat{\tau}_{\textnormal{el}} = Y \hat{\pi}$, with the regressor of a single actuator
\begin{equation}
    Y = \begin{bmatrix} 1 & Y_1 & Y_2 \end{bmatrix} \in \mathbb{R}^{1 \times 11},
    \label{eq:Y_form}
\end{equation}
where $\phi_1 = q - \theta_{\textnormal{s}} - \theta_{\textnormal{d}}$ and $\phi_2 = q - \theta_{\textnormal{s}} + \theta_{\textnormal{d}}$. For a manipulator with $n$ \ac{VSAs}, the regressor becomes a block-diagonal matrix with $n$ rows and $11n$ columns.

By leveraging this linear parameterization, the functions $h(x_1, x_2)$ and $l(x_1, x_2)$ of the adaptive backstepping controller are obtained directly in terms of $\hat{\pi}$, without repeating the hyperbolic formulation. Defining the estimated stiffness of each spring as
\begin{equation}
    \begin{split}
    \hat{\sigma}_i = \frac{\partial \hat{\tau}_{\textnormal{el}}}{\partial \phi_i}
    &= \hat{\pi}_{i,1} + 2\hat{\pi}_{i,2}\,\phi_i + 3\hat{\pi}_{i,3}\,\phi_i^2 \\
    &\quad + 4\hat{\pi}_{i,4}\,\phi_i^3 + 5\hat{\pi}_{i,5}\,\phi_i^4 ,
    \end{split}
    \label{eq:sigma_ABS}
\end{equation}
where $\hat{\pi}_{i,j}$ denotes the $j$-th entry of $\hat{\pi}_i$, we obtain
\begin{align}
    \hat{h}(x_1, x_2) &= \hat{\sigma}_1 (\dot q - \dot\theta_{\textnormal{d}}) + \hat{\sigma}_2 (\dot q + \dot\theta_{\textnormal{d}}) , \label{eq:h_ABS}\\
    \hat{l}(x_1, x_2) &= -\hat{\sigma}_1 - \hat{\sigma}_2 . \label{eq:l_ABS}
\end{align}

\subsection{Experimental Setup} 
 
\begin{figure}[htbp!]
    \centering
    \includegraphics[width=0.9\columnwidth]{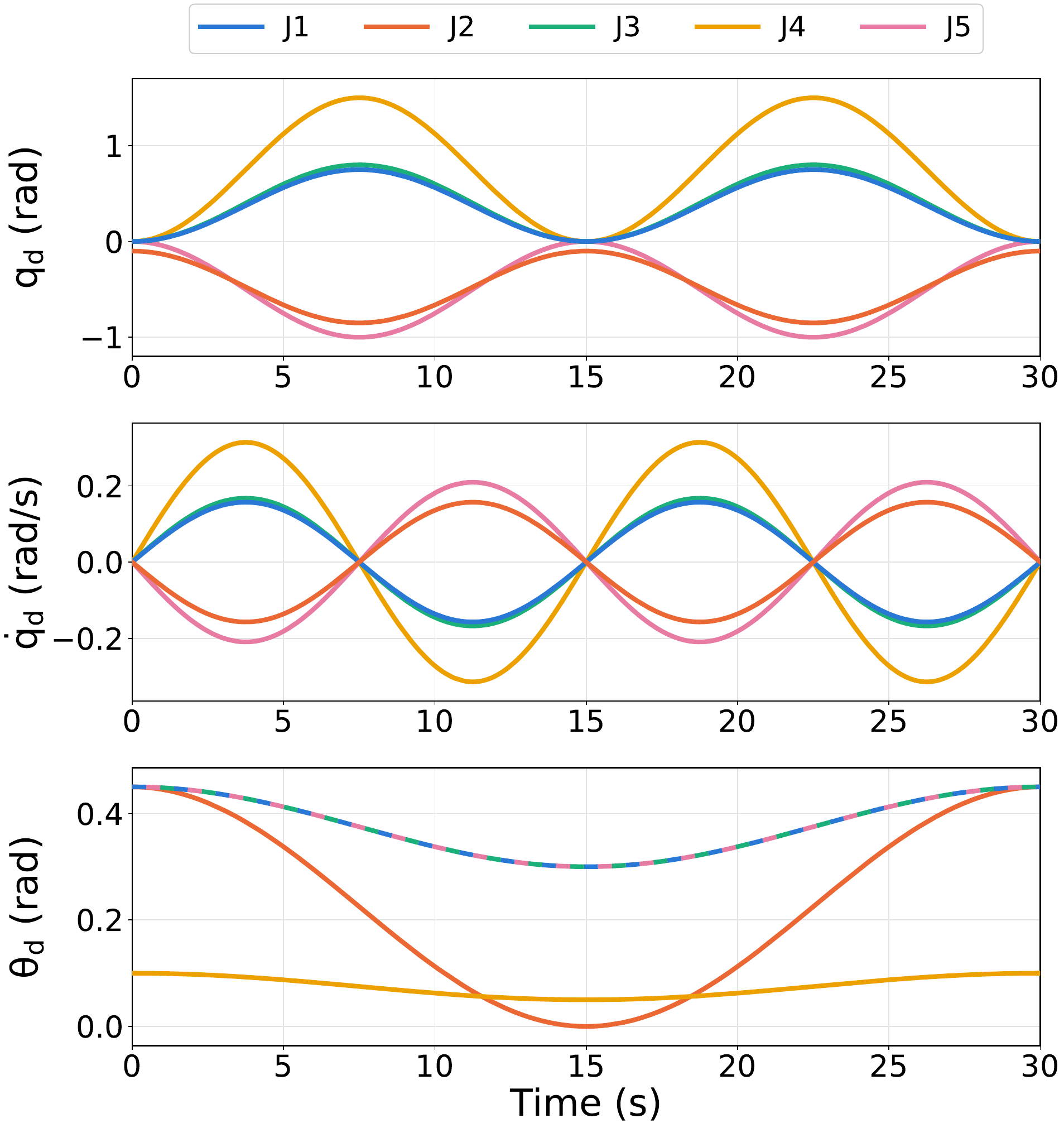}
    \caption{Reference trajectories in terms of desired joint positions, \(q\), and velocities, \(\dot{q}\), together with the external co-contraction input, \(\theta_\textnormal{d}\), for each joint of the experimental robotic arm.}
    \label{fig:references}
\end{figure}

The desired trajectory is provided directly in the joint space as a sinusoid with period $T = 15$~s, repeated for 20 consecutive cycles ($300$~s), which is smooth and therefore at least 4 times differentiable. The co-contraction $\theta_d$ is modulated sinusoidally with a period of $30$~s, i.e., two trajectory cycles, within a different range for each joint, so that the elastic characteristic varies continuously during the motion. The first $30$ seconds of the reference trajectories are reported in Fig.~\ref{fig:references}. 
To validate the effectiveness of the composite adaptive strategy, it is compared with the backstepping controller of Sec.~\ref{sec:back_vel}, using both the datasheet parameter values and those obtained via offline identification (Appendix~\ref{app:offline_identification}), the latter defining the best-performing non-adaptive baseline. 
For a fair comparison, the three controllers share exactly the same backstepping gains (Table~\ref{tab:software_params}), so that the differences in performance depend only on the elastic model parameters used. The composite adaptive controller starts from the datasheet parameters ($k_1 = k_2 = 0.02$~Nm, $a_1 = a_2 = 11$~rad$^{-1}$), and updates them online.

The software parameters used during the experiments are provided in Table~\ref{tab:software_params}.

\begin{table}[t]
\centering
\footnotesize
\setlength{\tabcolsep}{4pt}
\renewcommand{\arraystretch}{1.15}
\caption{Software parameters used in the control implementation. Vector entries refer to joints J1--J5.}
\label{tab:software_params}
\begin{tabular}{lc}
\hline
\textbf{Parameter} & \textbf{Value} \\
\hline
Control loop frequency & 100~Hz \\
Residual observer gain $a$ & 10 \\
$K_\textnormal{p}$ & $[60,\;60,\;480,\;240,\;480]$ \\
$K_\textnormal{v}$ & $[25,\;15.5,\;43.8,\;38.7,\;43.8]$ \\
$K_2$ & $[0.36,\;0.21,\;0.77,\;0.29,\;3.33]\times10^{3}$ \\
$\beta$ & $[0.86,\;0.50,\;1.85,\;0.71,\;24]\times10^{3}$ \\
Polynomial order & 5 \\
Direct gain $R_{\phi^1}$ & $[0.23,\;1.65,\;7.00,\;1.98,\;2.78]\times10^{5}$ \\
Direct gain $R_{\phi^3}$ & $[0.20,\;1.45,\;6.15,\;1.74,\;2.45]\times10^{3}$ \\
Direct gain $R_{\phi^5}$ & $[0.20,\;1.42,\;6.01,\;1.70,\;2.39]\times10^{2}$ \\
Even-order weight $w_\textnormal{e}$ & 0.01 \\
Indirect gain $K_{\textnormal{t}}$ & $[0.02,\;0.59,\;12.6,\;1.19,\;1.67]\times10^{3}$ \\
\hline
\end{tabular}

\vspace{2pt}
\parbox{\columnwidth}{\scriptsize
$R_{\phi^p}$ is the direct gain applied to the coefficients of the polynomial term $\phi^p$ of both springs. The adaptation gains of the even-order coefficients ($\pi_0$ and the terms $\phi^2$, $\phi^4$), which arise from the offsets $c_i$, are scaled by the weight $w_\textnormal{e}$.
}
\end{table}

\subsection{Results and Discussion}

The proposed control strategies are experimentally validated by comparing the tracking performance of the Composite Adaptive Backstepping against the non-adaptive Backstepping control, both with and without offline parameter identification. The performance is analysed along a reference trajectory in terms of joint positions and velocities, denoted as $q_i$ and $\dot{q}_i$ respectively, for all joints $i=1, \ldots, 5$. Each controller was tested in a single run of 20 consecutive cycles under identical conditions; the repetition of the reference over 20 cycles allows assessing the consistency of the performance across cycles.

\begin{figure*}[htbp!]
    \centering
    \includegraphics[width=1\textwidth]{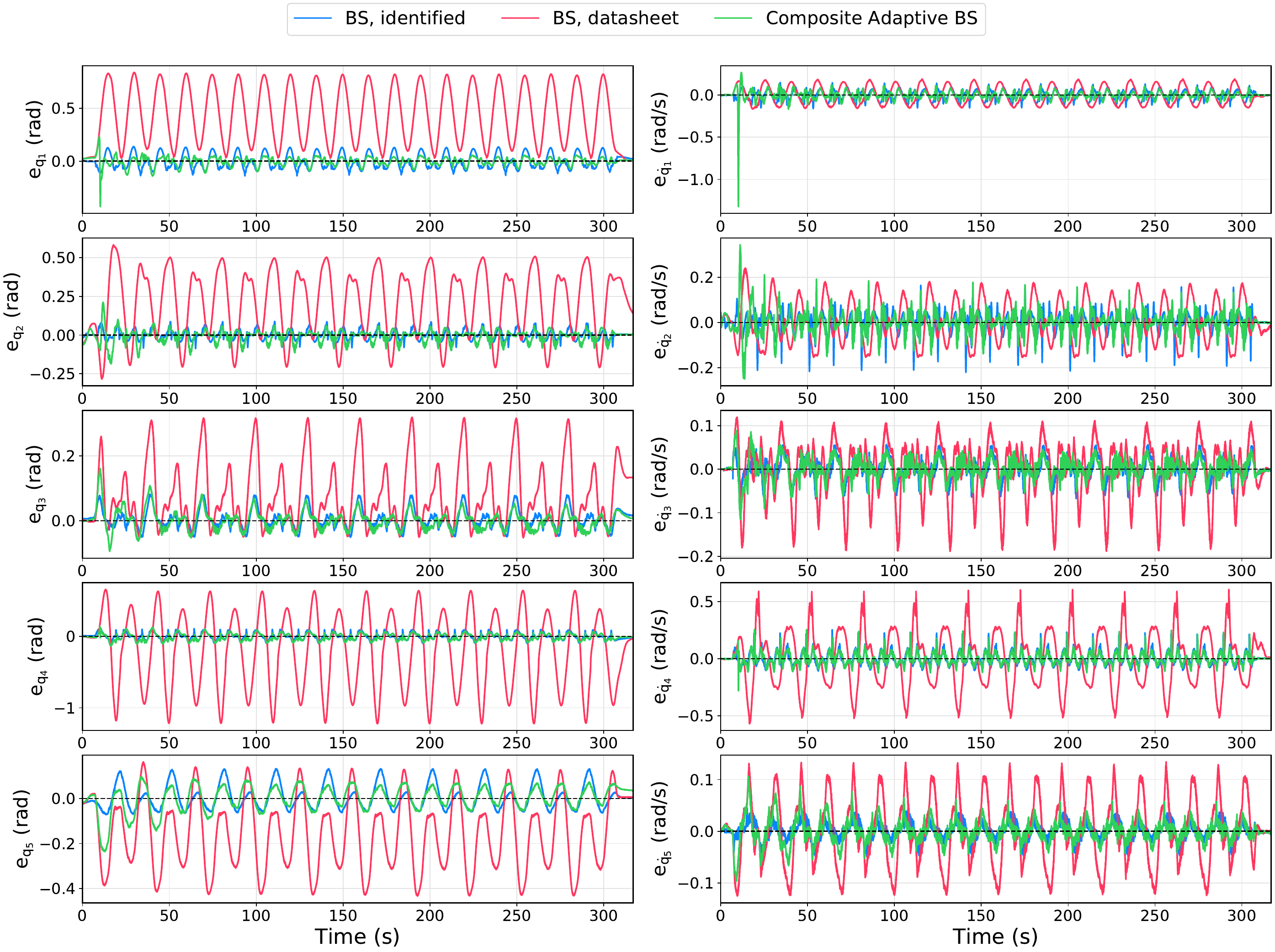}
    \caption{Tracking performance comparison for joint variables $q_1$ to $q_5$. The left column shows the joint position tracking error $e_{{q}_i}$ over time, while the right column illustrates the joint velocity tracking error $e_{\dot{q}_i}$. The curves highlight the behaviour of three different control strategies: Backstepping with identification (blue), Backstepping without identification (red), and the proposed Composite Adaptive Backstepping (green).}
    \label{fig:joint_tracking_errors}
\end{figure*}

\begin{figure*}[htbp!]
    \centering
    \includegraphics[width=1\textwidth]{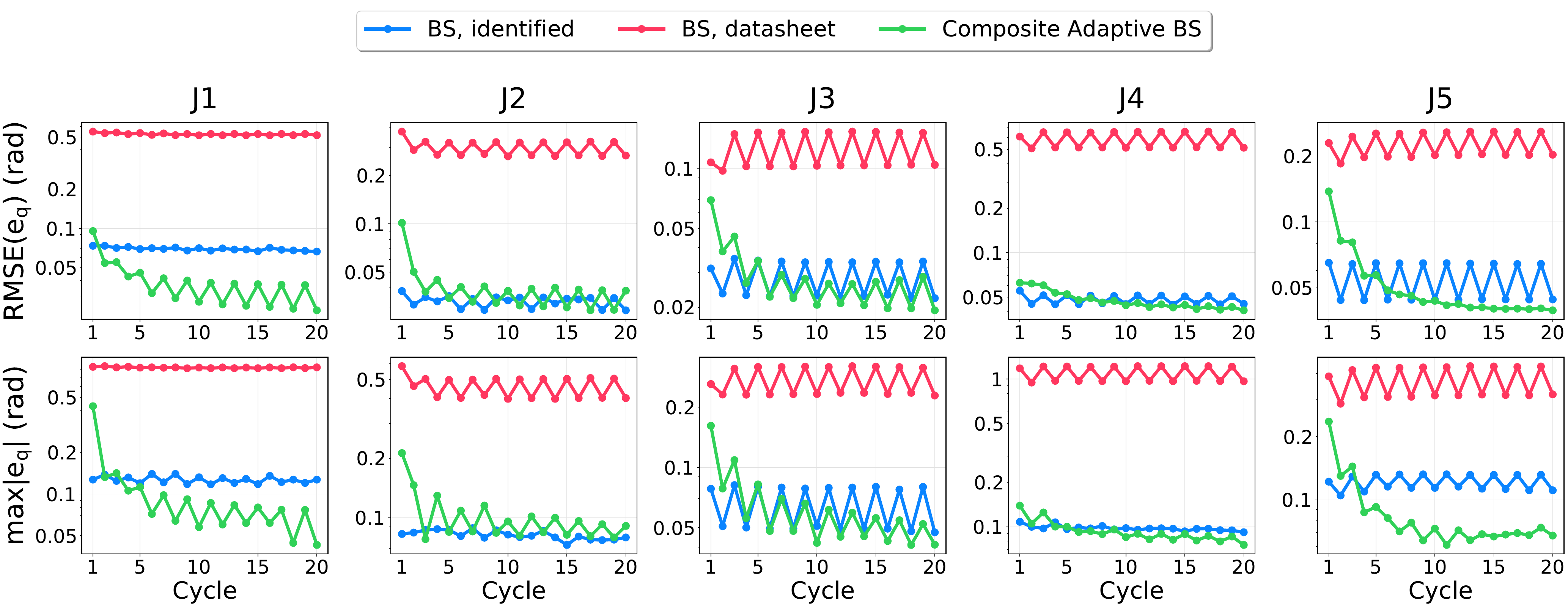}
    \caption{\ac{RMSE} and Maximum Absolute Value of the joint position tracking error for joint variables $q_1$ to $q_5$, respectively, in the first and the second row. The curves highlight the behaviour of three different control strategies: Backstepping with identification (blue), Backstepping without identification (red), and the proposed Composite Adaptive Backstepping (green).}
    \label{fig:err_cycles_compare}
\end{figure*}

Fig.~\ref{fig:joint_tracking_errors} reports the time evolution of the position and velocity joint tracking errors. As observed in these figures, the non-adaptive backstepping strategy, relying solely on the datasheet values of the elastic parameters, is unable to accurately track the desired trajectories, showing large deviations and significant overshoots. This highlights that a standard backstepping strategy is insufficient to compensate for parameter uncertainties within the elastic torque function. Consequently, the non-adaptive approach requires highly accurate parameter knowledge to function effectively. This is confirmed by evaluating the strategy's tracking performance using offline parameter identification. In this scenario, the controller successfully tracks the reference trajectory, substantially reducing the error amplitude. Nevertheless, after an initial adaptation phase, the Composite Adaptive version of the backstepping achieves comparable or better tracking performance without requiring offline identification.
To better illustrate the evolution of the tracking error, Fig.~\ref{fig:err_cycles_compare} reports the \ac{RMSE} and the maximum absolute position tracking error over each trajectory cycle. The results highlight the adaptive behaviour of the proposed strategy, showing a progressive improvement in tracking accuracy across successive cycles. In particular, during the first cycle, the offline-identified backstepping controller already exhibits satisfactory tracking performance. However, although the composite adaptation strategy initially yields larger tracking errors for most joints, it rapidly improves its performance, matching the identified backstepping controller after a few cycles and outperforming it on four of the five joints.
To quantitatively support the visual analysis, 
Table~\ref{tab:results} reports the \ac{RMSE} for both position and velocity tracking across all joints. 
The numerical data confirm the graphical results, highlighting that the Composite Adaptive strategy drastically reduces the error compared to the nominal backstepping. 
Furthermore, over the last four cycles, it achieves a lower position RMSE than the controller with offline identification on four of the five joints, and a comparable one on joint $2$ ($0.034$ vs. $0.032$ rad), while the velocity RMSE is lower on all joints.

\begin{table}[t]
    \centering
    \definecolor{bsident}{HTML}{0A6ED1}
    \definecolor{bsdatasheet}{HTML}{D62B4B}
    \definecolor{compositeabs}{HTML}{0B6E2E}
    \definecolor{tabband}{HTML}{ECEFF2}
    \newcommand{\tbMI}{\textcolor{bsident}{\bfseries BS-I}}
    \newcommand{\tbMD}{\textcolor{bsdatasheet}{\bfseries BS-D}}
    \newcommand{\tbMC}{\textcolor{compositeabs}{\bfseries CABS}}
    \footnotesize
    \setlength{\cmidrulewidth}{0.2pt}
    \setlength{\tabcolsep}{2pt}
    \renewcommand{\arraystretch}{1.25}
    \caption{Experimental tracking errors on the bench over 15-s trajectory cycles. For each joint, the RMS position error $e_q$ and RMS velocity error $e_{\dot q}$ are reported for the first cycle and over the last four cycles. BS-I: backstepping with identified parameters; BS-D: backstepping with datasheet parameters; CABS: composite adaptive backstepping. The best value per joint and metric is in bold.}
    \label{tab:results}
    \begin{tabular*}{\columnwidth}{@{\extracolsep{\fill}} llcccc}
        \toprule
        \multirow{2}{*}{\textbf{Joint}} &
        \multirow{2}{*}{\textbf{Controller}} &
        \multicolumn{2}{c}{\textbf{First Cycle}} &
        \multicolumn{2}{c}{\textbf{Last 4 Cycles}} \\
        \cmidrule(lr){3-4} \cmidrule(lr){5-6}
        & &
        \textbf{$e_q$ (rad)} & \textbf{$e_{\dot q}$ (rad/s)} &
        \textbf{$e_q$ (rad)} & \textbf{$e_{\dot q}$ (rad/s)} \\
        \midrule

        & \tbMI & \textbf{0.074} & \textbf{0.054} & 0.068          & 0.053          \\
        & \tbMD & 0.551          & 0.117          & 0.523          & 0.111          \\
        \multirow{-3}{*}{\textbf{J1}}
        & \tbMC & 0.095          & 0.193          & \textbf{0.031} & \textbf{0.034} \\
        \midrule

        & \tbMI & \textbf{0.038} & \textbf{0.046} & \textbf{0.032} & 0.043          \\
        & \tbMD & 0.377          & 0.124          & 0.296          & 0.094          \\
        \multirow{-3}{*}{\textbf{J2}}
        & \tbMC & 0.102          & 0.116          & 0.034          & \textbf{0.041} \\
        \midrule

        & \tbMI & \textbf{0.031} & \textbf{0.026} & 0.028          & 0.023          \\
        & \tbMD & 0.108          & 0.075          & 0.129          & 0.065          \\
        \multirow{-3}{*}{\textbf{J3}}
        & \tbMC & 0.069          & 0.052          & \textbf{0.024} & \textbf{0.019} \\
        \midrule

        & \tbMI & \textbf{0.055} & \textbf{0.054} & 0.048          & 0.057          \\
        & \tbMD & 0.611          & 0.299          & 0.587          & 0.247          \\
        \multirow{-3}{*}{\textbf{J4}}
        & \tbMC & 0.063          & 0.065          & \textbf{0.042} & \textbf{0.049} \\
        \midrule

        & \tbMI & \textbf{0.065} & \textbf{0.017} & 0.054          & 0.018          \\
        & \tbMD & 0.230          & 0.068          & 0.230          & 0.065          \\
        \multirow{-3}{*}{\textbf{J5}}
        & \tbMC & 0.138          & 0.048          & \textbf{0.040} & \textbf{0.016} \\
        \bottomrule
    \end{tabular*}
\end{table}

\begin{figure*}[htbp!]
    \centering
    \includegraphics[width=1\textwidth]{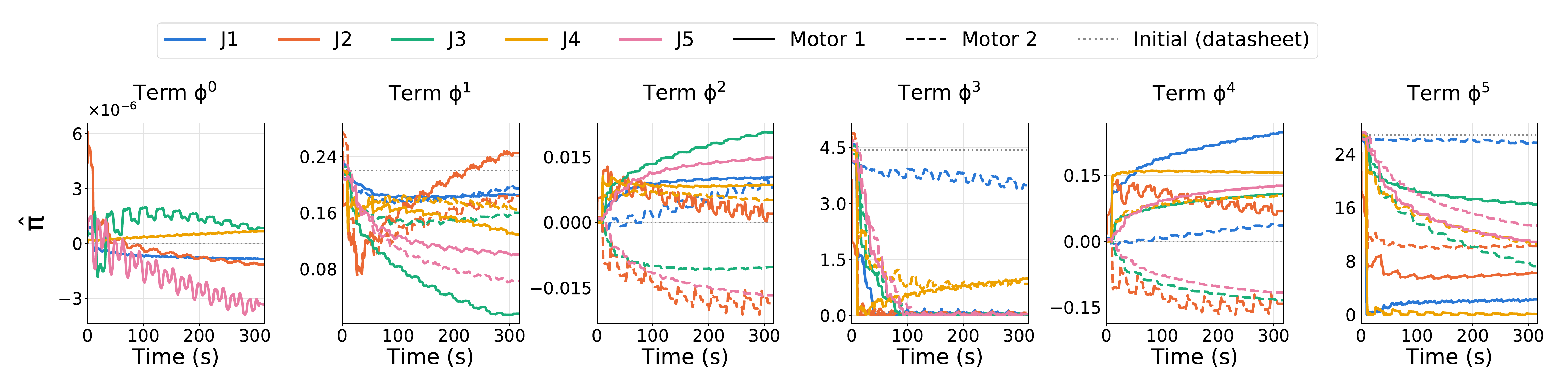}
    \caption{Evolution of the estimated parameter vector of both motors for each joint $\hat{\pi}_{Ji}$. Each column shows the corresponding polynomial term $y^k$ of the selected polynomial approximation. The constant term ($\phi^0$ is common to the two motors of a joint.}
    \label{fig:PARAM_EXP}
\end{figure*}

Finally, Fig.~\ref{fig:PARAM_EXP} illustrates the time evolution of the estimated parameter vectors for each motor of each joint, with each column corresponding to a polynomial term in the selected approximation. Starting from the nominal values of the elastic parameters, the composite adaptation law progressively adjusts their estimates to improve trajectory tracking performance at the link side. Notably, even as the system approaches steady-state operation, the estimated parameters exhibit small oscillations, reflecting the adaptation mechanism's ongoing compensation for residual unmodeled dynamics.

In conclusion, the parameter uncertainties within the elastic torque function critically affect the performance of model-based control strategies for elastic joints. While offline parameter identification guarantees good tracking performance, it requires a preliminary identification phase prior to execution, which is often impractical and fails to capture slow time-varying behaviours. The Composite Adaptive strategy addresses these critical issues by updating the parameter estimation online, driven simultaneously by the trajectory tracking error and the elastic model error.  

\section{Conclusion} \label{sec:conclusion}

 In this work, a novel composite adaptive backstepping control strategy for articulated soft robots has been presented. The proposed framework successfully addresses the challenges related to the strong dynamic coupling and the modeling uncertainties of the elastic torque. The control architecture combines a backstepping approach, formulated for both velocity-controlled and torque-controlled systems, with a composite adaptive law designed for the online update of the parameters.  To ensure applicability in real-world scenarios lacking joint force/torque sensors, the method integrates a residual-based observer for the accurate estimation of the elastic torque. Furthermore, the strategy has been successfully extended to the class of actuators characterized by nonlinearly parameterizable elastic models through a polynomial series approximation. A Lyapunov-based stability analysis formally proved the asymptotic convergence of the tracking errors and, under the \ac{PE} condition, the parameter estimation errors. Finally, numerical validations using three different elastic joint models and experimental tests conducted on a 5 \ac{DoFs} manipulator based on VSA-Cube modules confirmed the effectiveness, applicability, and remarkable robustness of the proposed controller in compensating for modeling uncertainties.  

 Future work will focus on exploring alternative functional bases paired with online truncation order selection, as well as achieving simultaneous tracking of desired joint trajectories and stiffness profiles.

\appendices

\section{}
\label{app:lemma1and2_proof}

This appendix presents the proofs of Lemma~\ref{lemma:lm1} and  \ref{lemma:lm2}.

\subsection{Proof of Lemma 1}
\label{sec:lemma1_proof}
We start by assuming the invertibility of the elastic torque dynamics and, therefore, observing that the third equation of \eqref{eq: BS control law} yields $\dot x_2 = v$.

Then, in order to force the state $x_2$ to follow the virtual control $\Gamma(x_1)$, we define the augmented Lyapunov function $W_2$, based on the elastic torque tracking error $e_{\tau} = \Gamma - x_2$, as
\begin{equation}
    W_2 = W_1 + \dfrac{1}{2}e_{\tau}^T K_2 e_{\tau} \, .
    \label{eq:W2_function}
\end{equation}
Considering $\dot{K_2}=0$, its time derivative is
\begin{equation}
    \dot{W}_2 = W_{1,x_1}(f + g\,x_2) + e_{\tau}^T K_2 \dot{e}_{\tau} \, ,
    \label{eq:W dot BS}
\end{equation}
where, for the sake of brevity, the dependence of the functions $ f$ and $g$ is omitted.
Given the torque error's dynamics, i.e., $\dot{e}_{\tau} = \dot{\Gamma} - \dot{x}_2$, and choosing the auxiliary input $v = \dot{x}_2$ as
\begin{equation}
    v = \dot{\Gamma} + K_2^{-1} \beta e_{\tau} + j
    \label{eq:v_def_BS}
\end{equation}
and reshaping the term 
\begin{equation}
    W_{1, x_1}(f + g\,x_2) = W_{1, x_1}(f + g \Gamma) - W_{1, x_1} g (\Gamma - x_2) \, ,
    \label{eq:decomp_Vx1}
\end{equation}
we can rewrite $\dot{W}_2$ as
\begin{equation}
    \begin{aligned}
        \dot{W}_2 = W_{1,x_1}(f + g \Gamma) - W_{x_1} g e_{\tau}  - e_{\tau}^T K_2 j - e_{\tau}^T \beta e_{\tau}
    \end{aligned}
\end{equation}
To cancel the cross-term, we choose $j$ as
\begin{equation}
    j = -K_2^{-1} g^T W_{1, x_1}^T \, .
    \label{eq:j_def_BS}
\end{equation}
The Lyapunov function time derivative becomes
\begin{equation}
    \dot{W}_2 = -\dot{e}^T K_{\textnormal{v}} \dot{e} - e_{\tau}^T \beta e_{\tau}\, ,
\end{equation}
and, notably,  $\dot{W}_2  \leq 0$. 
Remembering the consideration made for $\dot{W}_1$, the designed control law \eqref{eq: BS control law} ensures the global asymptotic convergence to zero of the position and velocity tracking errors, $e$ and $\dot{e}$, and the torque tracking error $e_{\tau}$. 

\subsection{Proof of Lemma 2}
\label{sec:lemma2_proof}

Once again, we start by linearizing the dynamics of $x_3$ in Eq.~\eqref{eq:backstepping_dyn3}, by inverting the motor dynamics as $u_{\tau} = z^{-1}(\gamma - w)$, considering $\gamma = \dot{x}
_3$. Then, we define the augmented Lyapunov function $W_3$, based on the error $e_{\dot{\theta}}$, as
\begin{equation}
    W_3 = W_2 + \dfrac{1}{2}e_{\dot{\theta}}^T K_3 e_{\dot{\theta}} \, .
    \label{eq:W3_function}
\end{equation}
Considering $\dot{K}_3=0$, its time derivative is
\begin{equation}
    \dot{W}_3 = W_{1,x_1}(f + g\,x_2) + W_{2,x_2}(h + l\,x_3) + e_{\dot{\theta}}^T K_3 \dot{e}_{\dot{\theta}} \, ,
    \label{eq:W dot BS}
\end{equation}
where, for the sake of brevity, the dependence of the functions $ f$, $g$, $h$, and $l$ is omitted. Reshaping the term 
\begin{equation}
    W_{2, x_2}(h + l\,x_3) = W_{2, x_2}(h + l\,u_{\dot{\theta}}) - W_{2, x_2} l (u_{\dot{\theta}} - x_3) \, ,
    \label{eq:decomp_Vx2}
\end{equation}
exploiting the control part defined in Eq.~\eqref{eq: BS control law}, and choosing the auxiliary input $\gamma = \dot{x}_3$ as
\begin{equation}
    \gamma = \dot{u}_{\dot{\theta}} + K_3^{-1} \alpha e_{\dot{\theta}}+ i
    \label{eq:v_def_BS}
\end{equation}
we can rewrite $\dot{W}_3$ as
\begin{equation}
\begin{aligned}
\dot{W}_3 = &\, W_{1,x_1}(f + g \Gamma) + W_{2, x_2}(h + l\,u_{\dot{\theta}}) \\
& - W_{2, x_2} l e_{\dot{\theta}}
- {e}_{\dot{\theta}}^T \alpha {e}_{\dot{\theta}}
- {e}_{\dot{\theta}}^T K_3 i \, ,
\end{aligned}
\end{equation}
where $\dot{e}_{\dot{\theta}}$ is the time derivative of the velocity motor error dynamics.
To cancel the cross-term, we choose $i$ as
\begin{equation}
    i = -K_3^{-1} l^T W_{2, x_2}^T \, .
    \label{eq:i_def_BS}
\end{equation}
The Lyapunov function time derivative becomes
\begin{equation}
    \dot{W}_3 = -\dot{e}^T K_{\textnormal{v}} \dot{e} - e_{\tau}^T \beta e_{\tau} - e_{\dot{\theta}}^T \alpha e_{\dot{\theta}}\, ,
\end{equation}
and, notably,  $\dot{W}_3  \leq 0$. Remembering the consideration made for $\dot{W}_1$, the designed control law \eqref{eq: BS control law} ensures the global asymptotic convergence to zero of the position and velocity tracking errors, $e$ and $\dot{e}$, the torque tracking error $e_{\tau}$, and the motor velocity error $e_{\dot{\theta}}$. 
\section{}
\label{app:offline_identification}

\subsubsection{Offline Identification Method}
For a system without a force/torque sensor, as in the VSA Cube used in the experimental validation, 
 the residual observer proposed in \cite{de2006collision, gaz2018model}, and briefly described in Section \ref{subsec:filtered_regressor}, can be used as information about the evolution of the elastic torque during the movements of the elastic actuator. 

\begin{figure}[t]
\centering
\includegraphics[width=1\columnwidth]{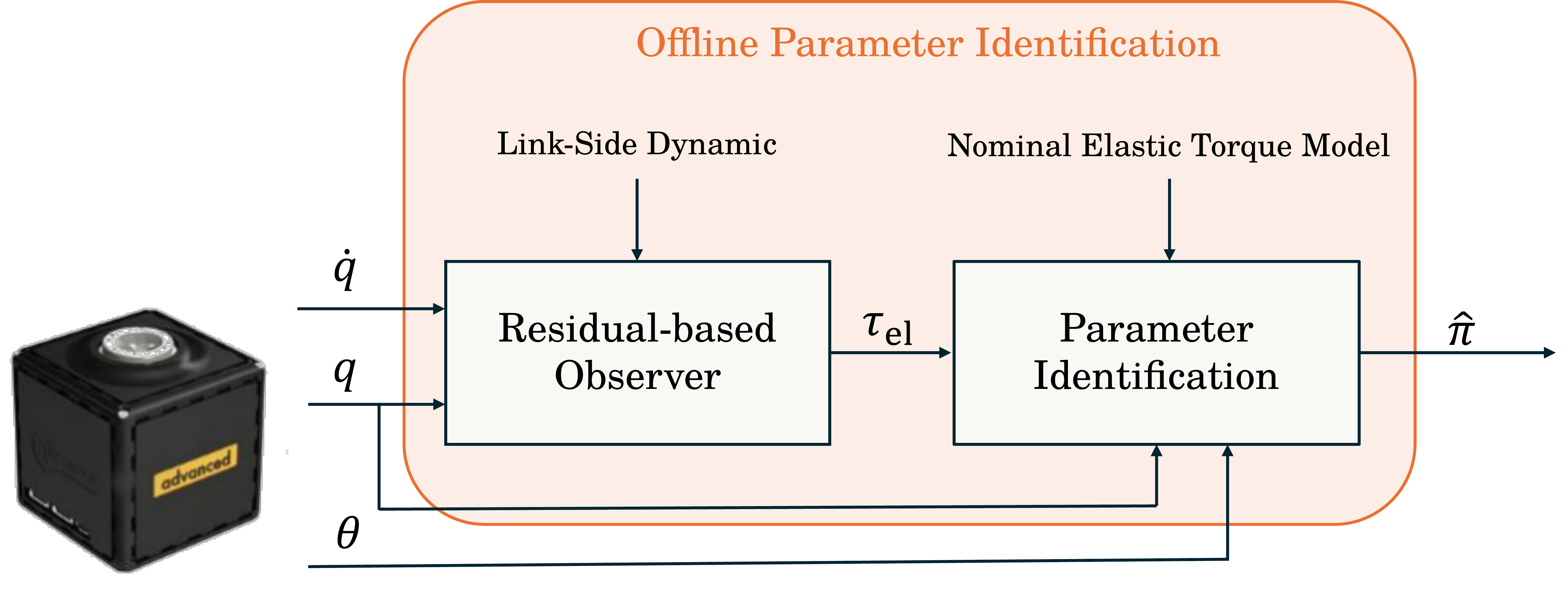}
\caption{Offline parameter identification scheme based on the residual method described in Sec.~\ref{subsec:filtered_regressor}.}
\label{fig:identification}
\end{figure}

Fig.~\ref{fig:identification} shows an overview of the identification scheme used. 
We formulate the identification problem as a constrained nonlinear optimization problem, denoting the vector of unknown parameters as $p_{\textnormal{u}}$ and the elastic torque estimation $\hat{\tau}_{\text{el}}$ acting on the joint in the $j^{\textnormal{th}}$ time step.
With the dataset of $N$ synchronized samples including the measured link positions $\bar{q}$, the positions of the motors $\theta_1$, $\theta_2$, and the estimated residual torque $\tau_{\text{res}}$, we define the Mean Squared Error (MSE) cost function $J(\pi)$ as follows
\begin{equation}
J(p_{\textnormal{u}}) = \sum_{j=1}^{N}\left(\hat{\tau}_{\text{el}, j}(p_{\textnormal{u}})-\tau_{\textnormal{el}, j}\right)^2 \, .
\label{eq:cost_function}
\end{equation}
In order to guarantee the physical validity of the optimized parameters and to guide the optimization process around the expected values based on the datasheet specification, we define the lower and upper bounds for the parameter vector $p_{\textnormal{u}}$, so that $p_{\textnormal{u}, \min}\leq p_{\textnormal{u}} \leq p_{\textnormal{u}, \max}$.
The optimization problem can then be defined as follows
\begin{equation}
    p_{\textnormal{u}}^* = \arg\min_{p_{\textnormal{u}}} J(p_{\textnormal{u}})$$$$\text{s. t.} \quad p_{\textnormal{u}, \min}\leq p_{\textnormal{u}} \leq p_{\textnormal{u}, \max} \, .
\end{equation}
It is solved numerically by using the L-BFGS-B (Limited-memory Broyden-Fletcher-Goldfarb-Shanno with Bounds) algorithm \cite{byrd1995limited}, which efficiently deals with bound constraints and uses an approximation of the Hessian matrix for fast convergence.

Finally, we propose a practical iterative solution. In the first iteration, the initial guess of the optimization problem is set equal to the nominal datasheet values. It can occur that, for a given actuator, the solution lies exactly on one of the bounds defined by the inequality constraints. In this case, the process iterates for this specific actuator, updating the initial guess to the optimal solution obtained in the previous iteration. This approach practically guarantees finding a physically meaningful solution while allowing for a broader exploration of parameters that are further from the datasheet values.

\begin{figure*}[htbp!]
    \centering
    \includegraphics[width=1\textwidth]{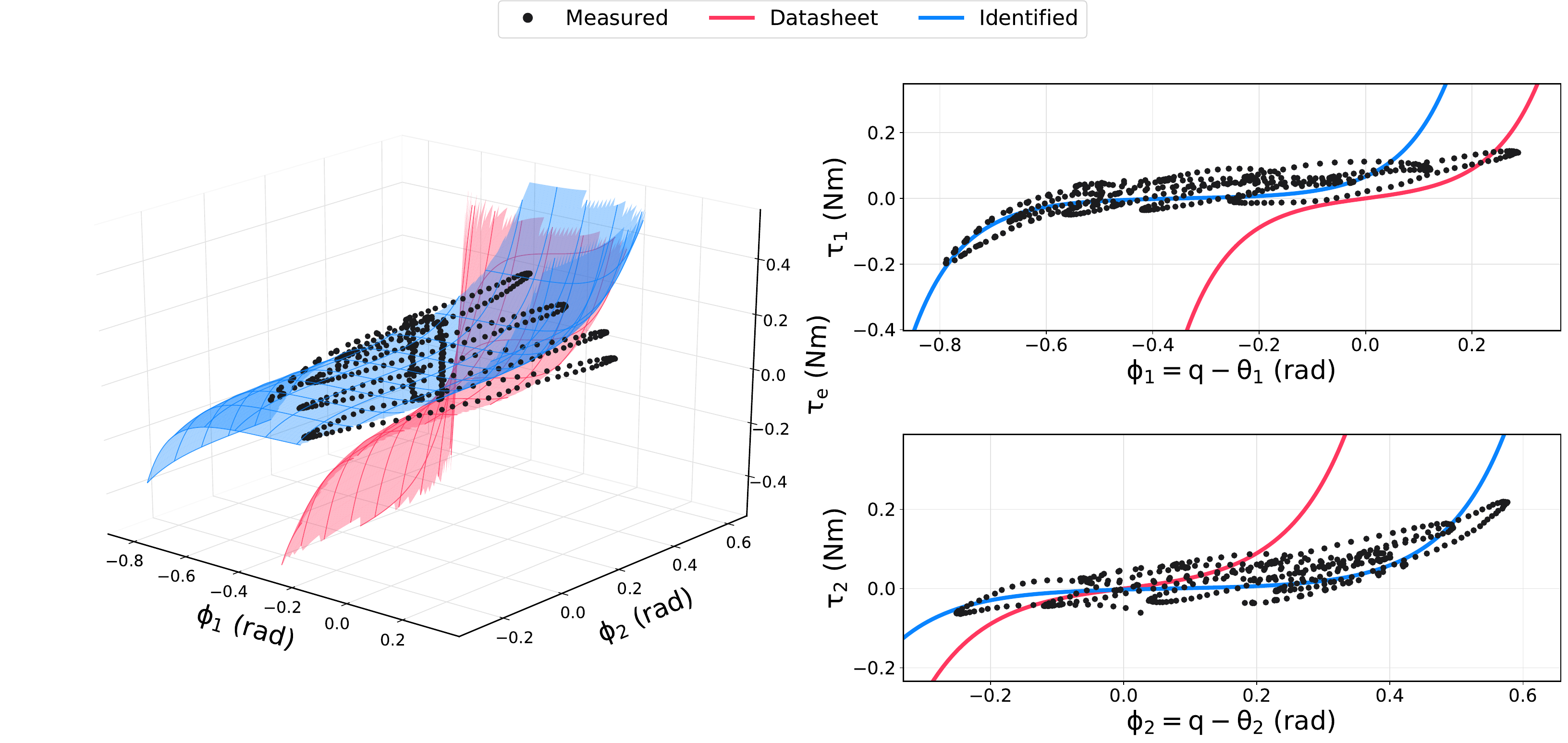}
    \caption{Identification of the joint elastic torque of the fourth joint. The nominal model (red line) and the identified one (blue line) are compared against the measured elastic torque. Left: 3D representation of the elastic torque $V_q$ as a function of the two deflections $\phi_1$ and $\phi_2$. Right: projections of the elastic torque onto the deflections of the first and second motor, respectively.}
    \label{fig:PARAM_ID}
\end{figure*}

\subsubsection{Offline Identification Results}
The identification is performed by exciting a large movement interval and motor preset to characterize the function over a large domain. Furthermore, the process is done in the same configuration as the presented experimental setup, in order to identify each actuator in the workload range.
The resulting parameters obtained by the offline identification are reported in Tab.~\ref{tab:identified_parameters}.
\begin{table}[t]
\centering
\footnotesize
\setlength{\tabcolsep}{3pt}
\renewcommand{\arraystretch}{1.15}
\caption{Offline identified parameters of the elastic torque model used by the identified backstepping baseline (BS-I).}
\label{tab:identified_parameters}
\begin{tabular}{ccccccc}
\hline
\textbf{Joint} & $a_1$ & $a_2$ & $k_1$ & $k_2$ & $c_1$ & $c_2$ \\
 & (rad$^{-1}$) & (rad$^{-1}$) & ($10^{-3}$\,Nm) & ($10^{-3}$\,Nm) & (rad) & (rad) \\
\hline
1 & 11.00 & 11.00 & 4.82  & 4.82  & 0.398 & $-0.109$ \\
2 & 13.25 & 13.25 & 0.76  & 0.76  & 0.088 & $-0.018$ \\
3 & 11.00 & 11.00 & 8.93  & 8.93  & 0.060 & $-0.066$ \\
4 & 11.00 & 11.00 & 3.08  & 3.08  & 0.342 & $-0.069$ \\
5 & 11.00 & 11.00 & 6.35  & 11.27 & 0.110 & $-0.151$ \\
\hline
\end{tabular}
\end{table}
Fig.~\ref{fig:PARAM_ID} reports the identification results for the fourth VSA Cube of the robotic arm, selected as a case study for the experimental validation. The nominal elastic torque model, defined by Eq.~\eqref{eq:elastic_torque_fun} and parameterized using the datasheet values, is compared with the identified model and the elastic torque estimated from experimental measurements through the residual method. 
It is worth noting that the nominal model differs significantly from the measured one, while the identified model more closely matches the experimental measurements.

\section{}
\label{app:models_sim}
\subsubsection{The SEA model}
For this class of systems, taking \cite{pratt1995series} as a reference, the elastic torque is given by
\begin{equation}
 \tau_{\textnormal{el}} = K_{\textnormal{s}} \, \phi(q,\theta) \, ,
 \label{eq:elastic_torque_fun_SEA}
\end{equation}
where $\phi$ represents the elastic deflection, and $K_{\textnormal{s}}$ is the constant spring stiffness, which in our case is considered as the unknown parameter. Consequently, this model is exactly linear in the unknown elastic parameter, where the regressor becomes $Y = \phi$ and $\pi = K_{\textnormal{s}}$. 

\subsubsection{The A VSA model}
For this category of systems, the elastic torque can be expressed as 
\begin{equation}
    \tau_{\mathrm{el}} = \sigma(\theta_2)\,\phi(q,\theta_1) \, ,
\end{equation}
where $\phi(q,\theta_1)$ represents the elastic deflection controlled by the position $\theta_1$ of one motor, and $\sigma(\theta_2) = \frac{\partial \tau_{\mathrm{el}}}{\partial \phi}$ is the elastic stiffness, which is actively modified by a dedicated second motor through $\theta_2$.
As a case study, we selected the CompAct-VSA proposed by \cite{tsagarakis2011new}. In this model, the elastic torque is equal to 
\begin{equation}
    \tau_{\mathrm{el}} = \frac{2 k_{\mathrm{s}} (n\theta_2)^2 \Delta^2}{(\Delta-n\theta_2)^2} (q-\theta_1) \, ,
    \label{eq:compact_tau}
\end{equation}
where $n$ and $\Delta$ are two constants representing, respectively, the rack-and-pinion transmission ratio and the total lever-arm length, and $k_{\mathrm{s}}$ is the unknown parameter representing the spring stiffness. Although $\sigma(\theta_2)$ varies with the position of the second motor, the elastic torque remains linear w.r.t. the selected unknown parameter $k_{\mathrm{s}}$. 

\subsubsection{The A-A VSA model}
Among these types of systems, the VSA-II proposed by \cite{schiavi2008vsa} is considered as a representative case study. Since both motors contribute simultaneously to the joint position and to the resulting stiffness, the elastic torque results as the sum of the contributions generated by the agonistic-antagonistic mechanisms, i.e., $\tau_{\mathrm{el}} = \tau_{\mathrm{el},1} + \tau_{\mathrm{el},2}$, with 
\begin{equation}
    \tau_{\mathrm{el},i} = k_i \, \beta_i\left(\frac{R_{\mathrm{L}}\cos\left(\frac{\phi_i}{2}\right)}{\sqrt{1-R_{\mathrm{L}}^2\sin^2\left(\frac{\phi_i}{2}\right)}} - 1\right), \ i\in\{1,2\},
    \label{eq:vsa2_elastic_torque_components}
\end{equation}
where $\phi_i = q - \theta_i$ is the deflection of each actuator $i\in\{1,2\}$, $k_i$ is the respective torsional spring coefficient, $R_{\mathrm{L}}$ is the transmission ratio associated with the considered mechanism, and $\beta_i$ is defined as $\beta_i=\arcsin\left(R_{\mathrm{L}}\sin\left(\frac{\phi_i}{2}\right)\right) - \frac{\phi_i}{2}$. The unknown elastic parameters selected are $k_1$, $k_2$, and $R_{\mathrm{L}}$. Due to the nonlinear dependence of the elastic torque on these parameters, an exact linear parameter representation $\tau_{\mathrm{el}}=Y\pi$ is not available. However, following the approach described in Sec.~\ref{subsec:taylor_exp}, a parameter-linear expression of the elastic torque can be found by using the polynomial expansion, which is introduced only for the composite adaptive formulation where a linear parameter representation is required.


\bibliographystyle{IEEEtran}
\bibliography{bibtex/Bibl}

\end{document}